\pdfoutput=1
\def\dexsmallcaptions{}
\documentclass[10pt,a4paper]{article}
\usepackage{nvidia-report}

\newif\ifintroonnewpage
\introonnewpagetrue
\newif\ifteaseronpagetwo
\teaseronpagetwofalse
\newif\ifprintkeywords
\printkeywordsfalse
\ifdefined\dexintroonpageone\introonnewpagefalse\fi%
\ifdefined\dexteaseronpagetwo\teaseronpagetwotrue\introonnewpagefalse\fi%

\renewcommand{\nvreportdate}{2026-12-7}
\renewcommand{\nvcopyrightyear}{2026}

\newcommand{\dextitle}{Dex-DAgger: Correcting Dexterous Hand Policies\\with a Compliant Active Leader Glove}
\newcommand{\dextitleoneline}{Dex-DAgger: Correcting Dexterous Hand Policies with a Compliant Active Leader Glove}
\newcommand{\dexauthors}{Alvin Zhu\textsuperscript{1,2}, Mengda Xu\textsuperscript{1}, Yifan Hou\textsuperscript{1}, Shenli Yuan\textsuperscript{1},\\Ken Goldberg\textsuperscript{2}, Pieter Abbeel\textsuperscript{2}, Linxi ``Jim'' Fan\textsuperscript{1,\dag}, Yuke Zhu\textsuperscript{1,3,\dag}}
\newcommand{\dexaffiliations}{\textsuperscript{1}NVIDIA\quad \textsuperscript{2}UC Berkeley\quad \textsuperscript{3}UT Austin}
\newcommand{\dexauthornote}{\textsuperscript{\dag}Equal advising}
\newcommand{\dexprojecturl}{https://research.nvidia.com/labs/gear/dex-dagger/}
\newcommand{\dexprojecturlshown}{research.nvidia.com/labs/gear/dex-dagger}

\newcommand{\dexteaserfileunedited}{unedited/correction-teaser.pdf}
\newcommand{\dexteasercaption}{\textbf{Dex-DAgger.} (a)~Remote compliant correction, illustrated on \emph{In-hand screwdriving}. The human corrects the robot hand through the kinematically matched active glove while the policy keeps running. The glove renders compliant feedback (red springs) toward the policy's intention (dashed). (b)~The corrective episodes collected with Dex-DAgger are aggregated with the initial demonstrations and the policy is retrained. (c)~Real-world policy rollouts.}
\newcommand{\dexteaserlabel}{fig:teaser}
\newcommand{\dexkeywords}{dexterous manipulation, imitation learning, compliant control, human intervention}

\newcommand{\dexbody}{\section{Introduction}
Imitation learning from human demonstrations has produced capable policies for fine-grained manipulation with grippers~\citep{zhao2023aloha,chi2023diffusion,chi2024umi,liu2025factr,black2025pi0,kim2024openvla}. Policies for multi-fingered dexterous hands, on the other hand, remain brittle on long-horizon, contact-rich tasks such as tool use and in-hand manipulation~\citep{han2026dexhil,li2026handitl,zhu2026vlapost,hsieh2026dexscrew,atar2026articulatedtools,andrychowicz2020dexterous,chen2023visualdexterity}. Dataset aggregation (DAgger) mitigates the compounding of errors outside the demonstrated states by collecting human corrections at on-policy states~\citep{ross2011dagger,kelly2019hgdagger,celemin2022iilsurvey,spencer2022eil,hoque2021thriftydagger,luo2025hilserl,physicalintelligence2025pistar06,welte2025iildexterous,hoque2022fleetdagger}. For a dexterous hand, however, human correction is difficult to collect. The human must take control within an ongoing grasp and adjust only the failing joints. Feedback of the policy's action lets the human keep a correction close to the policy's behavior and avoid large motion strategy changes. Feedback of environment contact lets the human correct a hand in contact without disturbing the grasp. We present \emph{Dex-DAgger}%
, a system that makes such corrections remote and compliant. It combines remote compliant DAgger, an interactive imitation learning algorithm built on compliance control, with a kinematically matched 16-degree-of-freedom (DoF) active glove.

Existing correction interfaces fall into four categories. (i)~A \emph{takeover} transfers full control to the human~\citep{kelly2019hgdagger,han2026dexhil,zhu2026vlapost}. The transition is not smooth when the human's hand pose does not match the policy's command~\citep{han2026dexhil,li2026handitl}. (ii)~\emph{Kinesthetic compliant correction} keeps the policy running while the human pushes directly on the robot~\citep{xu2025crdagger,li2026redex,losey2022physical}, which does not readily command a hand's individual joints and potentially places the human in the camera views. (iii)~\emph{Remote shared control} blends the human's motion with the policy's action~\citep{wang2024dexcap,li2026handitl,smith2026blendagger,dragan2013policy}. (iv)~\emph{Reverse teleoperation} keeps an actuated leader synchronized with the robot during policy execution~\citep{wu2025robocopilot,xu2025hacts,he2026dittox,ai2026i3l}, so that the human's hand pose matches the policy's command at takeover. Of these, only kinesthetic correction conveys the policy's action during the correction, and only on the robot. What remains open for a multi-fingered hand is how to convey the policy's action and environment contact to a remote human during the correction.

Dex-DAgger addresses this question with three principles. \textbf{Compliant correction with two feedback torques:} during an intervention, the glove leads the robot hand while the policy keeps running. The glove impedance controller renders two virtual springs: one toward the policy's intention, one reflecting the robot's contact. The spring torques update continuously with position, so corrections stay smooth. \textbf{Synchronization to the policy target:} while the policy runs, its joint targets command the robot hand and the glove tracks them. An intervention therefore starts from the action being executed, with only a small command step. \textbf{Kinematic matching:} each of the glove's 16 actuated joints corresponds to one of the 22 joints of the target robot hand. Targets, commands, and torques are exchanged joint by joint without retargeting.
Together, these principles enable interventions while the hand performs dynamic motions or remains in contact with the object, as in in-hand rotation and tool use. To our knowledge, Dex-DAgger is the first system to perform compliant DAgger remotely, through a leader--follower interface, rather than kinesthetically on the robot~\citep{xu2025crdagger,li2026redex}: the running policy's action is rendered as a compliant force at the leader during the correction itself. In summary, our contributions are:
\begin{itemize}
 \item \textbf{Remote compliant DAgger}, in which the glove's compliance controller renders two torques. Policy-intention feedback lets corrections remain smooth deltas that keep the policy's strategy and can return toward it. The robot's contact torque provides feedback of environment contact.
 \item \textbf{A kinematically matched active glove}: its 16 joints are matched to 16 of the target robot hand's 22 joints,
 and it tracks the policy and renders joint torques.
 \item \textbf{DAgger for complex dexterous tasks}: six real-robot tasks spanning tool use, in-hand manipulation, and precise insertion. One round of 20 \emph{corrective episodes} per task raises the success rate on all nine criteria by 0.20 to 0.60 (Fig.~\ref{fig:results}), from 0.29 to 0.69 in average end-to-end success. It outperforms a matched quantity of demonstrations, passive corrections, and takeover DAgger.
\end{itemize}
\section{Related Work}
\subsection{Interactive Imitation Learning}
DAgger aggregates expert labels at the states the learner visits~\citep{ross2011dagger}. HG-DAgger lets a human expert decide when to intervene on a running policy, so that the expert labels only the states in which they take control~\citep{kelly2019hgdagger}. IWR and Sirius re-weight intervention samples in training~\citep{mandlekar2020iwr,liu2023sirius}, and LazyDAgger reduces the context switches between human and autonomous control~\citep{hoque2021lazydagger}. For dexterous hands, DexHiL intervenes on the arm and the hand of a vision-language-action policy and post-trains it with intervention-aware sampling~\citep{han2026dexhil}. A post-training pipeline for high-DoF hands includes a DAgger stage~\citep{zhu2026vlapost}. To avoid a jump at takeover, Hand-in-the-Loop blends the human's correction with the policy's execution~\citep{li2026handitl}. BlenDAgger blends the policy's and the demonstrator's actions during an intervention~\citep{smith2026blendagger}, and DexCap adds residual \mbox{corrections} from motion-capture gloves during rollouts~\citep{wang2024dexcap}. Closest to our work are corrections under compliance control while the policy keeps running. CR-DAgger collects delta corrections through a compliant handle on the robot, so that the human senses the policy's intention, and learns a compliant residual policy~\citep{xu2025crdagger}. ReDex lets a human correct the failing fingers of a dexterous hand under compliant control while a frozen base policy commands the others~\citep{li2026redex}. Both act on the robot itself. In contrast, Dex-DAgger renders the policy's intention remotely, as a joint-space impedance at a hand leader, and retrains on the aggregated data.

\subsection{Dexterous Teleoperation and Wearable Interfaces}
Vision-based systems and motion-capture gloves retarget human hand motion to robot commands~\citep{handa2019dexpilot,qin2023anyteleop,wang2024dexcap,meattini2023handmapping,sivakumar2022telekinesis}. Being passive, they can neither follow a running policy nor render a torque to the human. Leader devices represent the command physically, as a kinematic replica of the robot that the human moves~\citep{wu2024gello,zhao2023aloha,du2025mile}. For hands, DOGlove combines motion capture with force feedback at five DoF and haptic feedback at the fingertips~\citep{zhang2025doglove}. Wearable interfaces such as DexUMI, DexEXO, and DEXOP couple the human's hand to the robot's kinematics for demonstration collection~\citep{xu2025dexumi,zhu2026dexexo,fang2025dexop}. Closer to a joint-level match, DITTO co-designs a 7-DoF hand with a motorized exoskeleton whose actuators map one-to-one to the hand's, for handheld data collection and bilateral teleoperation~\citep{palacios2026ditto}. Its joint-matched exoskeleton is reported to outperform fingertip retargeting to the same hand in teleoperation. Tilde teleoperates a soft DeltaHand through a kinematically twinned leader, with which it collects DAgger corrections~\citep{si2024tilde}. In contrast, the active glove extends this match to 16 actuated joints of a dexterous hand, with linkages that place the flexion axes at the finger joints. A running policy can thus drive the glove and render torques joint by joint.

\subsection{Reverse Teleoperation and Force Feedback}
Bilateral teleoperation reflects the follower's forces to the leader~\citep{lawrence1993stability,wang2019forcefeedbackgloves,dong2025gex,hokayem2006bilateral}. FACTR relays the forces on a follower arm to its leader arm and trains policies that attend to them~\citep{liu2025factr}. RoboCopilot and HACTS reverse the leader--follower relationship during policy execution. Their leader arms stay synchronized with the robot's, and the human takes over from them~\citep{wu2025robocopilot,xu2025hacts}. DITTO-X brings this synchronization and joint-level force feedback to a hand exoskeleton~\citep{he2026dittox}. In these systems, the correction itself remains a takeover. Once the human takes control, the policy's action is no longer conveyed. Haptic shared control instead renders the guidance of the automation as forces that the human can overrule~\citep{abbink2012haptic,zeestraten2018programming}. CHG-DAgger brings such cooperative control to interactive imitation learning~\citep{takahashi2024chgdagger}. Its co-leader is coupled in position with the policy and the follower, which tracks the mean of the policy's and the human's motion. In contrast, Dex-DAgger keeps the policy in the correction. The glove renders the running policy's intention and the robot's contact torque through compliance control, while the human's command alone drives the robot hand.
\begin{figure}[t]
 \centering
 \includegraphics[width=\textwidth]{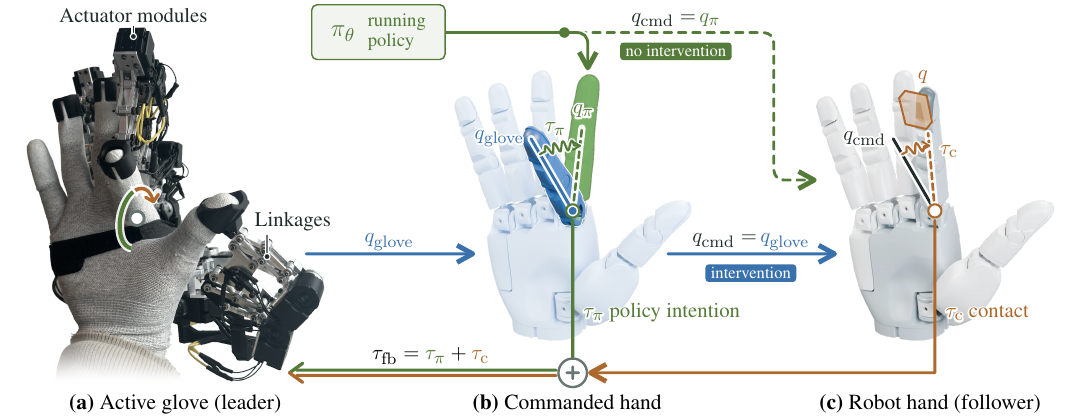}
 \caption{\textbf{Overview of Dex-DAgger.} (a)~During an intervention, the 16-DoF active glove worn by the human (leader) commands the robot hand. (b)~The commanded hand, $\qcmd=\qdemo$, with the policy target $\ap$. (c)~The robot hand (follower), stopped by an object at configuration $q$. The policy-intention feedback $\tau_\pi$ toward $\ap$ and the robot's contact torque $\tau_{\mathrm c}$ are then rendered at the glove joint as their sum $\tau_{\mathrm{fb}}$ (Eqs.~\eqref{eq:intention}--\eqref{eq:blend}). With no intervention, the policy's target commands the robot hand directly (dashed) and the glove tracks it. The CAD renders in (b) and (c) show one joint, the index finger's metacarpophalangeal (MCP) flexion, and the same law runs on all 16 glove joints. The glove does not command the hand's other six joints, five of the little finger and the thumb's metacarpophalangeal (MP) abduction.}
 \label{fig:overview}\label{fig:remote}
\end{figure}
\section{Dex-DAgger Method}
\label{sec:method}
Dex-DAgger comprises (i)~a manipulation policy that runs throughout collection, (ii)~a dexterous robot hand, and (iii)~a 16-DoF active glove worn by the human (Fig.~\ref{fig:overview}). During an intervention, the glove's compliance controller renders two feedback torques: policy-intention feedback and the robot's contact torque. The first is designed to keep the correction close to the running policy and to let it return toward the policy before hand-back, when the policy resumes. The corrective episodes are then aggregated with the initial demonstrations to retrain the policy. The glove's 16 actuated joints are kinematically matched to joints of the robot hand, and each can track a position target and render a torque (Sec.~\ref{sec:hardware}). All signals below are therefore exchanged joint by joint between the glove and the robot hand, without retargeting.

\subsection{Leader--Follower Command and Synchronization}
\label{sec:command}
\label{sec:modes}
\label{sec:sync}
All joint signals in this section are vectors in $\mathbb{R}^{16}$ with one entry per paired glove--robot joint, expressed in robot joint coordinates. We denote by
\begin{equation}
 \ap(t)=[\pi_\theta(o(t))]_{\mathrm{hand}}
 \label{eq:policy}
\end{equation}
the \emph{policy target}, i.e., the latest output of the policy $\pi_\theta$ for these joints given the observation $o(t)$, by $\qdemo(t)$ the glove's joint configuration, and by $q(t)$ the measured configuration of the robot joints. A control mode $m(t)\in\{0,1\}$ selects the source of the robot's command,
\begin{equation}
 \qcmd(t)=
 \begin{cases}
 \ap(t),&m=0\ \text{(policy execution)},\\
 \qdemo(t),&m=1\ \text{(intervention)}.
 \end{cases}
 \label{eq:command}
\end{equation}
During policy execution, the policy target commands the robot hand directly, and the glove's actuators track it without rendering a feedback torque. During an intervention, the \emph{glove command} $\qdemo$ drives the robot hand, and the human steers the glove against the two feedback torques of Secs.~\ref{sec:pull} and~\ref{sec:contact}. In both modes, the policy continues to compute $\ap$ from current observations. The glove controller runs at 100\,Hz.

Because the glove is synchronized to the policy target, the human's hand moves with the policy and an intervention starts from the command being executed. The glove tracks $\ap$ and not the robot's measured configuration $q$ because the two differ under contact. When an object stops a finger short of its command, the remaining difference presses the finger against the object. A glove that mirrored $q$ would command the configuration permitted by the object at the onset of an intervention and thereby release this pressure. A glove at $\ap$ instead takes over with the command unchanged.
\subsection{Policy-Intention Feedback}
\label{sec:pull}
During an intervention, the glove is governed by a joint-space compliance controller, implemented as an impedance controller~\citep{hogan1985impedance} that takes the glove's measured joint positions as input and outputs joint torques. It realizes a virtual spring--damper between the glove and the policy's current target,
\begin{equation}
 \tau_{\pi}=-Ke-D\dot e,\qquad e=\qdemo-\ap,
 \label{eq:intention}
\end{equation}
where $e$ is the \emph{error} between the glove command and the policy target, $\dot e=\dqdemo-\dap$ is its rate, and $K,D\in\mathbb{R}^{16\times16}$ are the virtual stiffness and damping. We refer to $\tau_\pi$ as the \emph{policy-intention feedback}. The stiffness term produces a restoring torque that grows with this error. This torque conveys the policy's intended action to the human haptically. The human sets the magnitude of a correction through the effort applied against it. The damping term acts on the velocity relative to the policy target and therefore does not resist motion that follows the policy. Because the policy keeps running during the intervention, the equilibrium of the virtual spring follows the policy's present target as the corrected robot reaches new states. As in CR-DAgger~\citep{xu2025crdagger}, and in contrast to a takeover, this compliance is designed to keep each correction small and smooth relative to the policy. Unlike in CR-DAgger, it is rendered in joint space at a remote leader, not at the robot.

\begin{figure}[t]
 \centering
 \includegraphics{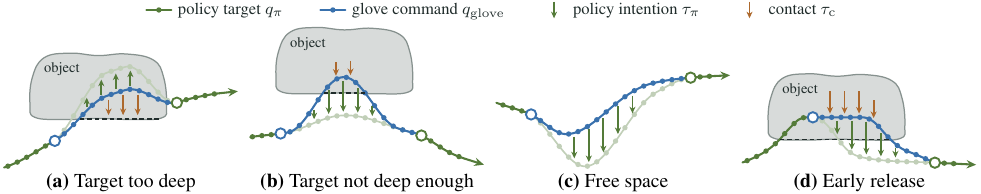}
 \caption{\textbf{Four examples of corrections (schematic).}
 While the policy commands the robot hand ($m=0$), the glove tracks the policy target $\ap$. During a correction ($m=1$), the human steers the glove command against the two feedback torques, drawn as arrows, while the policy target (faded) keeps running. In (a), the policy-intention feedback $\tau_\pi$ and the contact torque $\tau_{\mathrm c}$ oppose each other. In (b) and (d), both oppose the correction. In (c), only $\tau_\pi$ is rendered. Rings mark the start of each intervention (blue) and the hand-back (green). The command returns toward $\ap$ before each hand-back.}
 \label{fig:follow}
\end{figure}
\subsection{Contact Feedback}
\label{sec:contact}
The second torque, $\tau_{\mathrm c}\in\mathbb{R}^{16}$, is the \emph{robot's contact torque}, which reflects the robot's contact with the environment to the human. The same compliance controller renders it from joint positions alone, as a second virtual spring between the robot's command and its measured configuration,
\begin{equation}
 \tau_{\mathrm c}=-K_{\mathrm c}(\qcmd-q),
 \label{eq:spring}
\end{equation}
where $K_{\mathrm c}\in\mathbb{R}^{16\times16}$ is the stiffness of the reflection. In free space, the robot hand tracks its command and $\tau_{\mathrm c}$ vanishes. A small position deadband rejects the tracking error of free-space motion. When an object stops a finger short of its command, this difference grows and the glove renders a torque that opposes further motion into the contact (Fig.~\ref{fig:remote}(c)). This feedback requires no contact detection. The torque rises smoothly from zero as the command moves past the object's surface. The glove joint is not blocked, so the human can flex it further. The command then moves deeper into the object while the robot finger remains at its surface, so the robot hand presses harder and $\tau_{\mathrm c}$ grows in proportion.

\subsection{\texorpdfstring{Feedback Blending}{Feedback Blending}}
\label{sec:blend}
The feedback torque rendered at the glove is
\begin{equation}
 \tau_{\mathrm{fb}}=
 \begin{cases}
 0,&m=0,\\
 \tau_\pi+\tau_{\mathrm c}=-Ke-D\dot e+\tau_{\mathrm c},&m=1.
 \end{cases}
 \label{eq:blend}
\end{equation}
In the example of Fig.~\ref{fig:remote}, the glove commands 45$^\circ$, the policy target is 0$^\circ$, and an object stops the robot index at 20$^\circ$. Both torques then oppose further flexion, and their sum is rendered at the joint. During an intervention the robot receives $\qcmd=\qdemo$, so the feedback torques shape the command through the motion of the glove under the human's hand. In contact, the robot's contact torque persists even at $e\approx0$, so that the human can hold a grasp at the policy target while the contact remains rendered. The gains $K$, $D$, and $K_{\mathrm c}$ are set for each human operator, to their preference and strength, so no fixed values are reported. During an intervention, $K$ and $D$ are about 60\% of the gains used to track the policy target. The glove thus returns toward the policy target unless the human actively resists, yet the human can overcome the feedback to correct. When an intervention begins, the gains are ramped down from the tracking values to these values over 0.66\,s, so the glove softens gradually and control passes smoothly to the human.

\begin{figure}[t]
 \centering
 \includegraphics[width=\textwidth]{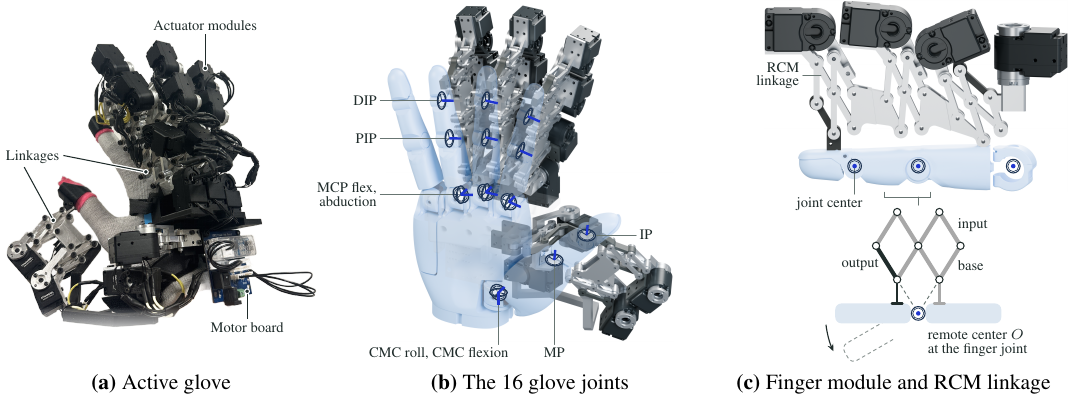}
 \caption{\textbf{Active glove design.} (a)~Photograph of the active glove. (b)~The 16 glove joints on a CAD render of the glove over the SharpaWave robot hand (pale-blue overlay), each marked at its center of rotation by a ring with the joint axis in blue. Two joints that share a center have two axes. (c)~CAD render of the index finger module, whose flexion joints are driven through RCM linkages above the finger. Below it, a schematic of one linkage, which turns its output link about a remote center $O$ at the finger joint. MCP, PIP, and DIP are a finger's metacarpophalangeal and proximal and distal interphalangeal joints. CMC, MP, and IP are the thumb's carpometacarpal, metacarpophalangeal, and interphalangeal joints.}
 \label{fig:glove}
\end{figure}
\subsection{Hand-Back}
\label{sec:transitions}
The robot's command changes its source at both ends of an intervention (Eq.~\eqref{eq:command}) and steps by the error $e$. When an intervention begins, $e$ is the glove's tracking error, which synchronization is designed to keep small. At hand-back, it is the correction's residual. Because $\tau_\pi$ restores the command toward the running policy, the human can let the glove command return toward $\ap$ before hand-back. The policy then resumes at a small error $e$ (Figs.~\ref{fig:follow} and~\ref{fig:screwing}(b)). Human operators are instructed to ease off gradually and to hand control back only once the policy-intention feedback has subsided. The glove command and the policy target then agree. A takeover provides no such restoring torque and can leave a \emph{gap} between the human's command and the policy target. The robot's command must traverse this gap when the policy resumes (Fig.~\ref{fig:screwing}). Such a step matters most when the object is supported only by the fingers, as in in-hand rotation, where it can dislodge the object.

\nocite{sharpa2026wave}%
\begin{dexwraptable}
 \caption{Active glove hardware}
 \label{tab:glove}
 \centering
 \footnotesize
 \begin{tabular}{@{}ll@{}}
  \toprule
  Actuated joints & 16: thumb, index, middle, ring (4 each)\\
  Matched robot hand & SharpaWave, 16 of its 22 joints\\
  Flexion transmission & RCM linkages\\
  Mass & $\approx$900\,g\\
  Actuators & 16 $\times$ DYNAMIXEL XM335-T323-T~\citep{robotis2026xm335}\\
  Interface & U2D2, U2D2 Power Hub Board\\
  Servo bus & TTL, 4\,Mbaud\\
  Compliance control & impedance, at the joints\\
  Controller rate & 100\,Hz\\
  Rendered feedback & policy intention $\tau_\pi$, contact $\tau_{\mathrm c}$\\
  \bottomrule
 \end{tabular}
\end{dexwraptable}
\par\ifdim\dimexpr\pagegoal-\pagetotal\relax<175pt\relax\newpage\fi
\subsection{Active Glove}
\label{sec:hardware}
\label{sec:matching}
The glove (Fig.~\ref{fig:glove}(a)) is designed for a specific target robot hand, the 22-DoF SharpaWave~\citep{sharpa2026wave}. It actuates the thumb, index, middle, and ring fingers with four joints each, labeled in Fig.~\ref{fig:glove}(b). The flexion joints are driven through remote-center-of-motion (RCM) linkages mounted above the fingers (Fig.~\ref{fig:glove}(c)), which rotate their output links about remote centers at the finger joints. Each joint is driven by its own servo (Table~\ref{tab:glove}), so that every joint can both track a position target and render a commanded torque. The six joints that the glove does not cover (Fig.~\ref{fig:overview}) take no part in a correction.

The glove is \textbf{kinematically matched} to the target robot hand. Each of its 16 joints corresponds to exactly one of the hand's 22 joints. The RCM linkages are designed so that the flexion joints of the glove and of the robot hand share their centers of rotation. This correspondence lets a single joint vector serve the policy, the human, and the feedback, with three consequences for correction. First, the policy's joint targets become the glove's servo setpoints through a fixed joint map (Sec.~\ref{sec:command}), without retargeting. The map accounts for the different ordering of finger abduction and metacarpophalangeal (MCP) flexion in the two kinematic chains. A synchronized glove is thereby designed to hold the human's finger joints, and not only the fingertips, in the posture of the robot hand.
Second, the feedback torques are rendered joint by joint in the same coordinates (Sec.~\ref{sec:blend}). A joint thus returns to the policy target in free space when the human does not act on it. Third, the recorded command is a joint vector in the policy's own action space and serves as the action label without conversion. Together, they let the human adjust part of a grasp, such as the placement of a single finger, without first reproducing the pose of the whole hand.

\begin{figure}[t]
 \centering
 \includegraphics[width=\textwidth]{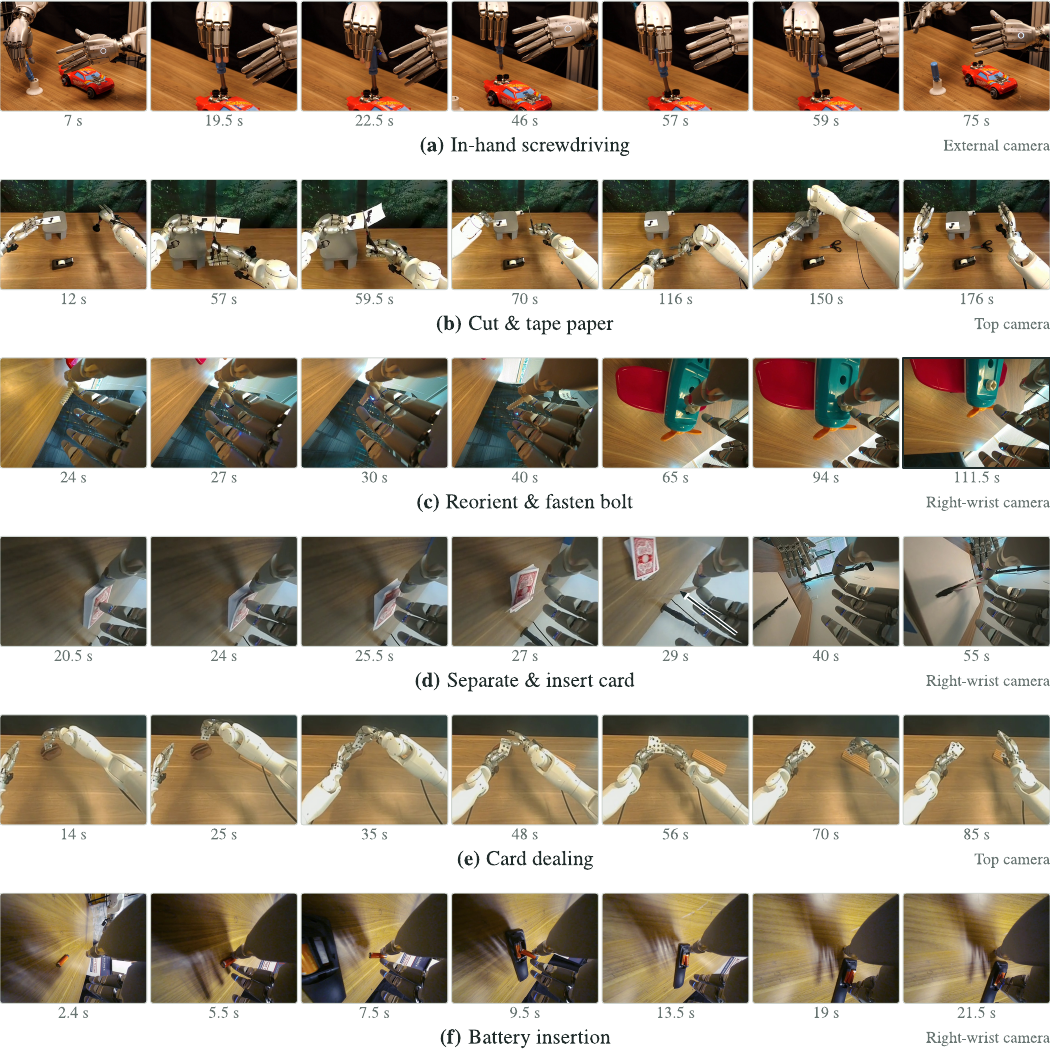}
 \caption{\textbf{Rollouts of the Dex-DAgger policy.} Frames from successful rollouts with their recording timestamps: (a)~\emph{In-hand screwdriving}, in which the tool is taken from its stand, turned in hand on two screws, and returned, (b)~\emph{Cut \& tape paper}, (c)~\emph{Reorient \& fasten bolt}, with the in-hand rotation and the screwing of one rollout, ending with the seated bolt after the fingers release (framed), (d)~\emph{Separate \& insert card}, sampled densely around the shuffle that sheds the extra cards, (e)~\emph{Card dealing}, and (f)~\emph{Battery insertion}. The arrow in (d) marks the single card that remains in hand.}
 \label{fig:rollouts}
\end{figure}
\begin{dexwrapblock}
\begin{minipage}{\columnwidth}
\small\raggedright
\refstepcounter{controlalgorithm}\label{alg:correction}
\hrule\smallskip
\textbf{Algorithm \thecontrolalgorithm: Dex-DAgger (one collection rollout)}
\smallskip\hrule\smallskip
\textbf{Inputs:} base policy $\pi_\theta$ with $\theta=\theta_0$ fixed during collection, gains $K,D,K_{\mathrm c}$.\par
\textbf{Initialize:} rollout buffer $\mathcal{B}\leftarrow\varnothing$.\par
\begin{tabularx}{\linewidth}{@{}r@{\quad}>{\raggedright\arraybackslash}X@{}}
1 & \textbf{While} the collection rollout is active:\\
2 & Read the observation $o$, the glove command $\qdemo$, the robot's joint configuration $q$, and the mode $m$.\\
3 & Update the policy target $\ap$ on each new policy output.\\
4 & \textbf{If} $m=0$: set $\qcmd=\ap$, track $\ap$ with the glove, and render $\tau_{\mathrm{fb}}=0$.\\
5 & \textbf{Else}: set $\qcmd=\qdemo$, compute $e$, $\dot e$, and the contact torque $\tau_{\mathrm c}$, and render $\tau_{\mathrm{fb}}=\tau_\pi+\tau_{\mathrm c}$ (Eq.~\eqref{eq:blend}).\\
6 & Send $\qcmd$ to the robot hand.\\
7 & Append $o$ and the action label $\qcmd$ to $\mathcal B$.\\
\end{tabularx}
\textbf{At rollout end:} add the episode to $\Dcorr$ (Sec.~\ref{sec:labels}).\par
\textbf{After the round:} retrain the policy on $\Dzero\cup\Dcorr$ (Eq.~\eqref{eq:learning}).\par
\smallskip\hrule
\end{minipage}
\end{dexwrapblock}
\par\ifdim\dimexpr\pagegoal-\pagetotal\relax<230pt\relax\newpage\fi
\subsection{Corrective Data and Retraining}
\label{sec:learning}
\label{sec:collection}
\label{sec:labels}
\label{sec:training}
Algorithm~\ref{alg:correction} summarizes one collection rollout. When the base policy begins to fail, the human presses a button to intervene, corrects the hand through the glove, and presses the button again to hand control back. Interventions are possible while the hand is in contact with the object, including during an in-hand rotation. Corrections act on the hand only, not on the arm, to study dexterous-hand DAgger in isolation. The policy continues to command the little finger and the rest of the robot. The robot thumb's MP abduction joint holds its last commanded angle. We refer to a stored collection rollout as an episode and to an evaluation rollout as a trial. Each corrective episode stores the observation with the robot's command $\qcmd$ as the action label (Eq.~\eqref{eq:command}). During a correction, this label is the glove command, including under contact, as the error between command and state produces the contact force~\citep{zhao2023aloha}. In one recorded corrective episode of \emph{In-hand screwdriving}, ten corrections of 2 to 9\,s each cover 40\,s of 135\,s (30\%).

After the collection round, the corrective episodes $\Dcorr$ are aggregated with the initial teleoperated demonstrations $\Dzero$. The policy is then retrained by imitation learning,
\begin{equation}
 \theta_1\in\arg\min_\theta
 \mathbb{E}_{(o,a)\sim p_w(\Dzero\cup\Dcorr)}
 [\ell(\pi_\theta(o),a)],
 \label{eq:learning}
\end{equation}
where $\theta_1$ denotes the parameters after the round, $\ell$ the imitation loss, $a$ the recorded action label, and $p_w$ a sampler. Relative to the steps of the initial demonstrations, it weights the steps inside intervention windows by 4 and the policy-executed steps of corrective episodes by 0.5. The factor of 4 follows CR-DAgger, which samples a fixed period after the start of an intervention four times as often~\citep{xu2025crdagger}. We apply it to the whole intervention window. The lower weight on policy-executed steps follows the re-weighting of intervention and non-intervention samples in IWR and Sirius~\citep{mandlekar2020iwr,liu2023sirius}. In our experiments, the base policy $\pi_\theta$ is GR00T~2, a world-action model~\citep{nvidia2026gr00t2}, post-trained on $\Dzero$ for each task. One round adds 20 corrective episodes per task (Sec.~\ref{sec:methods}). All compared policies use the same training recipe.
\section{Experiments}
\label{sec:experiments}
Our experiments are designed to answer four questions. (i) Does one round of Dex-DAgger corrections improve a base policy? (ii) Does the same number of additional demonstrations yield a comparable gain? (iii) How do corrections with the active glove compare with corrections collected with a passive glove, which provides neither synchronization nor force feedback? (iv) Does remote compliant correction improve the policy more than takeover correction? All experiments are conducted on a Tianji Marvin M6 dual-arm robot equipped with two SharpaWave hands.

\subsection{Tasks}
\label{sec:tasks}
We consider six real-robot tasks that span tool use, in-hand manipulation, and precise insertion (Fig.~\ref{fig:rollouts}).

\noindent\textbf{In-hand screwdriving:} The robot takes a screwdriver from its stand, tightens two screws on a toy car by rotating the tool in hand, and returns the screwdriver to the stand. The screwdriver is supported only by the fingers, which must maintain contact throughout the rotation to keep the tool from falling. This task stresses the hand-back. When the policy resumes, a step in the hand command can dislodge an unsupported tool or drive the hand out of the training distribution. %
The task is scored on two criteria, one per screw (\emph{screw 1} and \emph{screw 2}). A screw counts as a success if the tip of the screwdriver is inserted into the head of the screw and the screw is then tightened until less than one thread remains.

\noindent\textbf{Cut \& tape paper:} One hand holds a paper strip while the other cuts off a piece with scissors, and the piece is then taped onto a block. Cutting is scored as a piece being cut off the paper strip and taping as the cut piece being taped onto the block, as two separate criteria.

\noindent\textbf{Reorient \& fasten bolt:} The robot reorients a bolt in hand, seats it in a toy airplane, and screws it in. It is scored on two criteria: \emph{IHR + insertion} (IHR: in-hand rotation), its first stage, and \emph{fasten}, the end-to-end success, which also requires the screwing. The second stage is additionally scored on its own, starting from an inserted bolt (\emph{screwing only}, Fig.~\ref{fig:screwing}(c)).

\noindent\textbf{Separate \& insert card:} The robot picks up cards from a deck, shuffles off any extra cards so that exactly one remains in hand, and slides that card through a slot in a box. Success requires exactly one card to be inserted.

\noindent\textbf{Card dealing:} One hand supports the deck while the other fans the cards, separates one, and deals it onto the table. Grasping or dealing several cards at once counts as a failure.

\noindent\textbf{Battery insertion:} The robot picks up a battery from the table, places it on a battery compartment, and presses it in. Success requires the battery to be seated in the compartment.

\subsection{Compared Methods and Evaluation Protocol}
\label{sec:methods}
\noindent\textbf{Base policy:} GR00T~2 post-trained on the initial demonstrations of each task: 80 episodes for \emph{In-hand screwdriving} and 50 for each of the other tasks. The demonstrations are collected by conventional teleoperation without the active glove.

\noindent\textbf{Dex-DAgger (ours):} One round of remote compliant DAgger adds 20 corrective episodes per task (Sec.~\ref{sec:training}).

\noindent\textbf{Matched quantity:} The corrective episodes are replaced by the same number of additional teleoperated demonstrations, so that the quantity of data is matched.

\noindent\textbf{Passive corrections:} Corrections are collected with the active glove with all its actuators switched off, which emulates a passive motion-capture glove. This glove provides neither synchronization nor force feedback. It keeps the joint map of the active glove and commands the same joints, so that retargeting is not a factor in the comparison. We tested two mappings from the glove to the robot hand. With absolute positions, the robot hand jumps when the intervention begins, because the human's hand and the robot hand do not match. This jump often perturbs the scene. With relative positions, the correction starts wherever the human's hand happens to be within its limited workspace. The human can then reach the end of this range at a pose that is unsuitable for the robot hand, from which it cannot, for example, close a pinch. For the more dexterous tasks, \emph{Reorient \& fasten bolt} and \emph{Cut \& tape paper}, usable corrections could not be collected with either mapping. Three expert human operators attempted them for about an hour without a single successful corrective rollout (n/c in Fig.~\ref{fig:results}). Nor could usable passive corrections be collected on \emph{In-hand screwdriving}. This condition is therefore evaluated on \emph{Separate \& insert card}, \emph{Card dealing}, and \emph{Battery insertion}.

\begin{figure}[t]
 \centering
 \includegraphics[width=\textwidth]{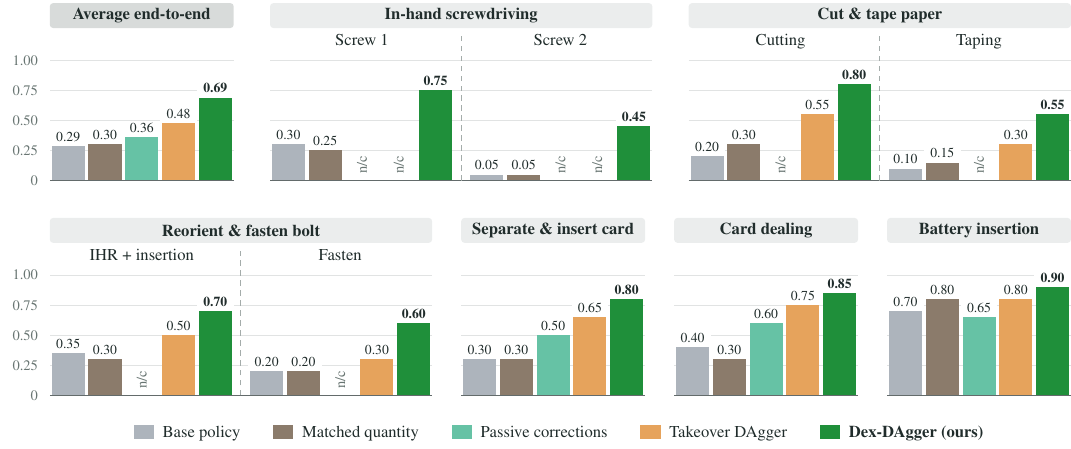}
 \caption{\textbf{Policy success rates.} End-to-end success rate of each method on the nine criteria of the six tasks, 20 trials per bar, ten with each of two inference seeds, and its average over the six tasks (each task's last criterion), in which a task without a rate (n/c) counts at the higher of the base-policy and matched-quantity rates. IHR: in-hand rotation. n/c: corrections not collectable (Sec.~\ref{sec:methods}). Screwing only is reported in Fig.~\ref{fig:screwing}(c).}
 \label{fig:results}
 \dexresultsguard
\end{figure}
\noindent\textbf{Takeover DAgger:} Corrections are collected by takeover, the conventional form of intervention in human-in-the-loop DAgger~\citep{kelly2019hgdagger}. Once the human intervenes, their command replaces the policy's target and the policy plays no part in the correction ($\tau_\pi=0$). To provide this baseline with every other advantage of our system, we collect it on the same active glove. The glove is synchronized to the policy before the takeover and renders the robot's contact torque. Takeover from a synchronized leader is also how reverse-teleoperation systems intervene~\citep{wu2025robocopilot,xu2025hacts,he2026dittox}. The comparison therefore contrasts two ways of correcting and not two devices: takeover and remote compliant correction, which renders the policy's intention throughout the correction. On \emph{In-hand screwdriving}, usable takeover corrections could not be collected (n/c in Fig.~\ref{fig:results}). At hand-back, the human's command differs from the policy's target, and the resulting command step dislodges the tool or drives the hand out of the training distribution.

Passive corrections and takeover DAgger are trained with the same sampling weights as Dex-DAgger (Sec.~\ref{sec:training}). The demonstrations added for the matched-quantity baseline are weighted like the initial demonstrations.
Each evaluation follows the protocol of the dexterous-hand post-training benchmark of GR00T~2~\citep{nvidia2026gr00t2} and comprises 20 trials, 10 with each of two random seeds of the policy's inference. Fig.~\ref{fig:results} reports the resulting success rates and, for each method, the average end-to-end success rate over the six tasks. In this average, each task counts by its last criterion. A task without a rate counts at the higher of the base-policy and matched-quantity rates.
\section{Results}
\label{sec:results}
\subsection{Effect of One Correction Round}
As shown in Fig.~\ref{fig:results}, one round of Dex-DAgger corrections improves the success rate of the base policy on all nine criteria. The gain is at least 0.20 on every criterion and reaches 0.60 on cutting. The average end-to-end success rate rises from 0.29 to 0.69. These results suggest that a single round of 20 corrective episodes per task is sufficient to substantially improve a dexterous policy on all six tasks.

\subsection{Comparison with a Matched Quantity of Demonstrations}
With the same number of demonstrations instead of corrections, the success rate stays close to that of the base policy. This policy and the Dex-DAgger policy are trained on the same number of episodes per task, the initial demonstrations and 20 added episodes. The matched-quantity policy remains within 0.10 of the base policy on every criterion and in average end-to-end success (0.30 against 0.29). It scores 0.10 to 0.55 below Dex-DAgger. These results suggest that corrections collected at the states the policy reaches are more informative than the same number of new demonstrations.

\subsection{Comparison with Passive Corrections}
Passive corrections yield a gain of 0.20 over the base policy on \emph{Separate \& insert card} and on \emph{Card dealing}, against 0.50 and 0.45 for Dex-DAgger. Dex-DAgger succeeds in 33 of 40 trials on these two criteria against 22 for passive corrections. On \emph{Battery insertion}, passive corrections do not improve the base policy (0.65 against 0.70), whereas Dex-DAgger reaches 0.90. We attribute this to the mismatch between the glove and the robot hand when an intervention begins and between the human's command and the policy at hand-back. Both mismatches are three to four times larger than with Dex-DAgger (Table~\ref{tab:handback}) and likely add noise to the corrective data. Moreover, Dex-DAgger collected corrective episodes on all six tasks. With the passive glove, usable corrections could not be collected for \emph{In-hand screwdriving}, \emph{Reorient \& fasten bolt}, or \emph{Cut \& tape paper} (Sec.~\ref{sec:methods}). These results suggest that an active glove with synchronization and force feedback yields more useful corrections than a glove with neither. They also suggest that it makes corrections collectable on tasks where they could not be collected with the passive glove.

\begin{figure}[t]
 \centering
 \includegraphics[width=\textwidth]{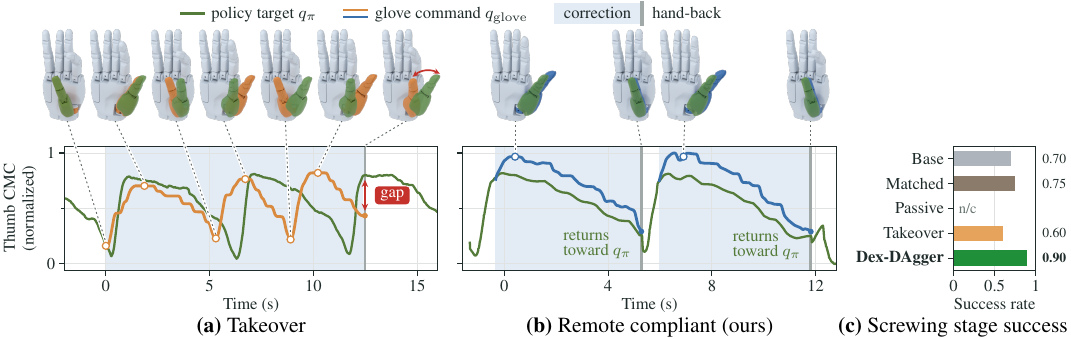}
 \caption{\textbf{Takeover and compliant correction of a screwing motion.} The policy target is the thumb CMC command recorded in a \emph{Reorient \& fasten bolt} policy rollout (two excerpts, normalized), and the glove commands from the same rollout are overlaid for comparison. (a)~In a takeover the human screws with their own turns, one more than the policy, and leaves a gap at hand-back. (b)~Two remote compliant corrections: each starts as the joint begins a turn, enlarges the policy's own turn, and returns to the policy target, up to a small residual, before hand-back. (c)~Success rate on screwing only, from an inserted bolt (20 trials each): only takeover DAgger is below the base policy. The hands show the thumb at the glove command (orange, blue) and policy target (green).}
 \label{fig:screwing}
\end{figure}
\subsection{Comparison with Takeover DAgger}
\label{sec:takeover-results}
Takeover DAgger is collected on the same active glove, with the same synchronization and contact torque (Sec.~\ref{sec:methods}). The two methods are thus compared on equal hardware. What separates them is how a correction is made: in a takeover, the human's command replaces the policy's. In a remote compliant correction, the human corrects around the policy's intention, which the glove renders throughout. On the seven criteria for which takeover corrections could be collected, Dex-DAgger scores 0.10 to 0.30 higher on every one. It succeeds in 104 of 140 trials against 77 for takeover DAgger. These results suggest that remote compliant correction yields more useful corrective data than takeover.

The screwing stage of \emph{Reorient \& fasten bolt} is also scored on its own, from an inserted bolt (Fig.~\ref{fig:screwing}(c)). Notably, takeover DAgger degrades the policy on this stage relative to the base policy (0.60 against 0.70), whereas Dex-DAgger reaches 0.90. A closer inspection shows that the takeover corrections introduce a different strategy. Once in control, the human completes the screwing motion with their own turns instead of the policy's, as illustrated in Fig.~\ref{fig:screwing}(a). We attribute the degradation to this change of strategy, which is likely too large to be learned from 20 corrective episodes, and to the gap it leaves at hand-back. The same explanation is consistent with cutting and taping, the other precise criteria, where the difference is 0.25 on each. In a remote compliant correction, by contrast, the virtual spring keeps the human on the policy's own turns, which are enlarged where the policy falls short. Each correction returns toward the policy before hand-back (Fig.~\ref{fig:screwing}(b)). The measured error at hand-back is about three times smaller than after a takeover (Sec.~\ref{sec:handback}). On \emph{In-hand screwdriving}, the tool is supported only by the fingers. Takeover corrections could not be collected at all on this task, because the step at hand-back dislodges the tool (Sec.~\ref{sec:methods}). Remote compliant correction, in contrast, raises the success rate from 0.30 to 0.75 on the first screw and from 0.05 to 0.45 on the second.

\begin{dexwraptable}
 \caption{Error at intervention start and hand-back}
 \label{tab:handback}
 \centering
 \footnotesize
 \setlength{\tabcolsep}{4.2pt}%
 \begin{tabular}{@{}lccc@{}}
  \toprule
  & Start of intervention & \multicolumn{2}{c}{Hand-back}\\
  \cmidrule(lr){2-2}\cmidrule(l){3-4}
  Method & RMS error & RMS error & Per-joint error\\[-1.5pt]
  & (deg) & (deg) & (min--max, deg)\\
  \midrule
  \multicolumn{4}{@{}l}{\emph{All 22 joints of the robot hand}}\\
  Passive corrections & $5.31 \pm 1.22$ & $10.33 \pm 1.44$ & 0--32.23\\
  Takeover DAgger & $1.23 \pm 0.27$ & $10.12 \pm 1.59$ & 0--47.12\\
  Dex-DAgger (ours) & $1.32 \pm 0.48$ & $\mathbf{3.19 \pm 0.52}$ & 0--11.05\\
  \addlinespace
  \multicolumn{4}{@{}l}{\emph{16 joints actuated by the glove}}\\
  Passive corrections & $6.23 \pm 1.43$ & $12.11 \pm 1.69$ & 0.041--32.23\\
  Takeover DAgger & $1.44 \pm 0.32$ & $11.87 \pm 1.87$ & 0.042--47.12\\
  Dex-DAgger (ours) & $1.54 \pm 0.56$ & $\mathbf{3.74 \pm 0.61}$ & 0.033--11.05\\
  \bottomrule
 \end{tabular}

 \vspace{3pt}
 \parbox{\columnwidth}{\footnotesize Error between the command and the policy target, RMS over the joints named, in degrees. Mean~$\pm$~SD over five human operators.}
\end{dexwraptable}
\par\ifdim\dimexpr\pagegoal-\pagetotal\relax<250pt\relax\newpage\fi
\subsection{Error at Hand-Back and Intervention Start}
\label{sec:handback}
We further measure the error between the glove command and the policy target at the start of an intervention and at hand-back, where the robot's command steps by $e$ (Sec.~\ref{sec:transitions}). We measure it in corrective episodes of an isolated study on a screwing task, with $5$ different human operators over $5$ episodes each. We report its root-mean-square (RMS) value over all 22 joints of the robot hand, including the six that the glove does not control, since a step on any joint can disturb the grasp. It tests the two design principles of Sec.~\ref{sec:transitions} directly.

As shown in Table~\ref{tab:handback}, the start of an intervention distinguishes the synchronized glove from the passive one. Both methods collected on the synchronized active glove begin within about $1.3^\circ$ of the policy target. Passive corrections lack synchronization and begin at $5.31^\circ$, a step four times larger.

Hand-back, in turn, distinguishes the two ways of correcting. Dex-DAgger hands back at $3.19^\circ$. Takeover DAgger, on the same glove and from the same start, hands back at $10.12^\circ$. This step is three times larger and as large as that of passive corrections ($10.33^\circ$). Over the 16 joints actuated by the glove alone, where the human controls the hand-back, Dex-DAgger hands back at $3.74^\circ$, against $11.87^\circ$ and $12.11^\circ$. For the single joint with the largest error, the step is $11.05^\circ$ with Dex-DAgger, against $47.12^\circ$ and $32.23^\circ$. This difference is large relative to the spread across human operators (Table~\ref{tab:handback}).

These results suggest that Dex-DAgger is the only one of the three methods that keeps both command steps small. Synchronization appears to limit the step when an intervention begins. The policy-intention feedback appears to limit it at hand-back. This is consistent with Sec.~\ref{sec:methods}, where the step at hand-back prevented takeover corrections on \emph{In-hand screwdriving}. The jump at the start of an intervention likewise perturbed the scene with the passive glove. %
Although the glove does not command the MP abduction joint of the robot hand's thumb, the policy keeps this joint nearly constant. With Dex-DAgger, its command steps by only $0.42^\circ$ on average when it is released at hand-back.

\subsection{Task-Level Analysis}
We describe, for each task, the main failures of the base policy and how the corrections address them (rollouts in Fig.~\ref{fig:rollouts}).
\textbf{In-hand screwdriving:} The grasp is often unstable after a turn, and the corrections restabilize or regrasp the screwdriver before the next one.
\textbf{Cut \& tape paper:} The handle of the scissors fits only two fingers and leaves space around them, so the scissors slip out when force is applied incorrectly. The corrections spread the index and middle fingers to hold them firmly, which yields the largest gain of the nine criteria. In taping, the pinch is often too weak or the tape is pressed onto the paper poorly. The corrections shift the pinch toward the side of the index finger, which offers more contact area, and add a short sliding motion that transfers the tape securely.
\textbf{Reorient \& fasten bolt:} The middle finger can under-rotate the bolt in hand, and an imperfectly seated bolt leaves the screwing motion off center. The corrections adjust the starting position of the fingers for screwing, and Dex-DAgger is the only method that improves both stages (Fig.~\ref{fig:screwing}(c)).
\textbf{Separate \& insert card:} The base policy drives the thumb into the stack and pinches, which often takes several cards. The corrections add a slight thumb rotation and a shuffling motion that separate a single card reliably, and a small motion of the index finger and thumb that corrects the card's angle at insertion.
\textbf{Card dealing:} The thumb sometimes pushes too hard while fanning, which drops cards, or several cards are taken at once.
\textbf{Battery insertion:} The base policy already succeeds in 0.70 of its trials and sometimes presses the battery down at a slightly wrong angle. Additional data from most methods appears to help.

In each case, the correction is a small change of finger placement or motion at the state where the base policy fails. Overall, Dex-DAgger achieves the highest success rate of all methods on all nine criteria.
\section{Limitations}
\label{sec:discussion}
Dex-DAgger has several limitations. Our evaluation covers a single round of corrections on six tasks with 20 trials per condition, on one robot and one policy class. The comparisons are matched in the number of collected episodes and not in human time. Remote compliant correction is designed for corrections that remain close to the policy's behavior. A failure that calls for a completely different strategy must be corrected against the policy-intention feedback. We do not study how its stiffness trades adherence to the policy against the freedom to correct. The contact torque is rendered from joint positions alone. It therefore does not convey to the human a contact that does not displace a joint from its command. Finally, the glove is matched to one robot hand, so that a different hand requires a new matched design. It does not cover the little finger or the thumb's MP abduction. Corrections act on the hand only, while the policy continues to command the rest of the robot.
\section{Conclusion}
We presented \textbf{Dex-DAgger}, a remote compliant DAgger system for dexterous robot hands. During an intervention, a kinematically matched 16-DoF active glove commands the robot hand while the policy keeps running. Its compliance controller renders policy-intention feedback and the robot's contact torque, which keeps each correction close to the running policy. On six real-robot tasks spanning tool use, in-hand manipulation, and precise insertion, one round of 20 corrective episodes per task raised the success rate on all nine criteria by 0.20 to 0.60. Dex-DAgger outperformed a matched quantity of demonstrations, passive corrections, and takeover DAgger. These results demonstrate that remote compliant correction and a kinematically matched active glove together enable correction-based learning for long-horizon, highly dexterous manipulation. In future work, we will scale up Dex-DAgger to a larger range and quantity of tasks and extend our design to different robot hands. The hardware design and the code will be released on the project website.
\section*{Acknowledgments}
This work was done during Alvin Zhu's internship at the NVIDIA GEAR Lab, in collaboration with UC Berkeley. We thank Ruijie Zheng, Dantong Niu, Kevin Lin, Dejun Guo, Yuvan Sharma, Zhuoyang Liu, Chuizheng Kong, Minyoung Hwang, Yulong Li, Aileen Liao, Zhenyang Chen, Seungjae Lee, Gloria Whang, and Aaron Fielden for constructive discussions and technical support. We thank Taha Haboub, Christian Soto, Christopher Olivares, Maynor Padilla Lopez, Lily Jiang, and Shivani Srinivasan for real-robot operation, data collection, and evaluation. Pieter Abbeel holds concurrent appointments as a Professor at UC Berkeley and as an Amazon Scholar. This paper describes work performed at UC Berkeley and is not associated with Amazon.
}
\hypersetup{pdftitle={Dex-DAgger: Correcting Dexterous Hand Policies with a Compliant Active Leader Glove},pdfauthor={Alvin Zhu, Mengda Xu, Yifan Hou, Shenli Yuan, Ken Goldberg, Pieter Abbeel, Linxi "Jim" Fan, Yuke Zhu},pdfsubject={Dexterous manipulation and interactive imitation learning},pdfkeywords={dexterous manipulation, imitation learning, compliant control, human intervention}}
\newcommand{\ap}{q_{\pi}}
\newcommand{\qdemo}{q_{\mathrm{glove}}}
\newcommand{\qcmd}{q_{\mathrm{cmd}}}
\newcommand{\dqdemo}{\dot{q}_{\mathrm{glove}}}
\newcommand{\dap}{\dot{q}_{\pi}}
\newcommand{\Dzero}{\mathcal{D}_0}
\newcommand{\Dcorr}{\mathcal{D}_{\mathrm{corr}}}
\newif\ifdexsubmission
\ifdefined\dexsubmission\dexsubmissiontrue\fi

\newcommand{\dexresultsguard}{\begingroup
 \def\ddfBar##1##2##3{}%
 \def\ddfMark##1##2##3{}\def\ddfPending##1##2{}%
 \def\ddfNone##1##2##3{\def\dexcell{##3}\def\dexopen{TBD}\ifx\dexcell\dexopen\ifdexsubmission
  \PackageError{dexdagger}{Open TBD cell in the results chart (criterion ##1, method ##2)}{Evaluate the cell and rebuild the chart, or compile in draft mode, before submission.}\fi\fi}%
 \ddfBar{1}{1}{0.30}%
\ddfBar{1}{2}{0.25}%
\ddfNone{1}{3}{n/c}%
\ddfNone{1}{4}{n/c}%
\ddfBar{1}{5}{0.75}%
\ddfBar{2}{1}{0.05}%
\ddfBar{2}{2}{0.05}%
\ddfNone{2}{3}{n/c}%
\ddfNone{2}{4}{n/c}%
\ddfBar{2}{5}{0.45}%
\ddfBar{3}{1}{0.20}%
\ddfBar{3}{2}{0.30}%
\ddfNone{3}{3}{n/c}%
\ddfBar{3}{4}{0.55}%
\ddfBar{3}{5}{0.80}%
\ddfBar{4}{1}{0.10}%
\ddfBar{4}{2}{0.15}%
\ddfNone{4}{3}{n/c}%
\ddfBar{4}{4}{0.30}%
\ddfBar{4}{5}{0.55}%
\ddfBar{5}{1}{0.35}%
\ddfBar{5}{2}{0.30}%
\ddfNone{5}{3}{n/c}%
\ddfBar{5}{4}{0.50}%
\ddfBar{5}{5}{0.70}%
\ddfBar{6}{1}{0.20}%
\ddfBar{6}{2}{0.20}%
\ddfNone{6}{3}{n/c}%
\ddfBar{6}{4}{0.30}%
\ddfBar{6}{5}{0.60}%
\ddfBar{7}{1}{0.30}%
\ddfBar{7}{2}{0.30}%
\ddfBar{7}{3}{0.50}%
\ddfBar{7}{4}{0.65}%
\ddfBar{7}{5}{0.80}%
\ddfBar{8}{1}{0.40}%
\ddfBar{8}{2}{0.30}%
\ddfBar{8}{3}{0.60}%
\ddfBar{8}{4}{0.75}%
\ddfBar{8}{5}{0.85}%
\ddfBar{9}{1}{0.70}%
\ddfBar{9}{2}{0.80}%
\ddfBar{9}{3}{0.65}%
\ddfBar{9}{4}{0.80}%
\ddfBar{9}{5}{0.90}%
\endgroup}
\newcommand{\doi}[1]{doi: \href{https://doi.org/#1}{\nolinkurl{#1}}}
\newcounter{controlalgorithm}
\AtEndDocument{\typeout{DEXCOUNT figure=\arabic{figure} table=\arabic{table} equation=\arabic{equation} algorithm=\arabic{controlalgorithm}}}
\renewcommand{\nvrunningtitle}{\dextitleoneline}
\renewcommand{\nvaddressshown}{\dexprojecturlshown}
\renewcommand{\nvabstracttail}{ Videos are available at \href{\dexprojecturl}{\ttfamily\nolinkurl{\dexprojecturlshown}}.}
\graphicspath{{figures/}}

\begin{document}
\ifintroonnewpage\nvspreadtrue\else\nvspreadfalse\fi
\nvtitleblock{\dextitle}{\dexauthors}{\dexaffiliations}{\dexauthornote}{\dexprojecturl}
\ifteaseronpagetwo
  \nvteaserfloat{\dexteaserfileunedited}{\dexteasercaption}{\dexteaserlabel}
\else
  \nvteaser{correction-teaser.pdf}{\dexteasercaption}{\dexteaserlabel}
\fi
\begin{abstract}
Human-in-the-loop DAgger improves a robot policy by training on human corrections of its failures. Correcting a dexterous hand requires feedback of the policy's intended action and of the hand's contact with the object. A takeover replaces the policy's command with the human's and conveys nothing about the policy's intention. The command can then jump and disturb a grasped object, and the human can introduce large motion strategy changes. We present Dex-DAgger, a remote compliant DAgger system for long-horizon, contact-rich dexterous hand tasks such as tool use and in-hand rotation. Dex-DAgger leverages compliance control to render policy-intention and environment-contact feedback through an active glove. The human can thus correct the hand while the policy keeps running, and return toward it before hand-back. The 16-degree-of-freedom glove is kinematically matched to joints of the target robot hand and synchronized to the running policy. With one round of 20 corrective episodes per task, Dex-DAgger raises the average end-to-end success of a post-trained GR00T 2 world-action model on six real-robot tasks from 0.29 to 0.69. The same number of additional demonstrations reaches 0.30, and takeover DAgger on the same synchronized glove reaches 0.48. These results show that remote compliant correction and kinematically matched hardware together enable learning for highly dexterous manipulation.
\end{abstract}

\ifprintkeywords\nvkeywords{\dexkeywords}\fi
\nvendopening
\section{Introduction}
Imitation learning from human demonstrations has produced capable policies for fine-grained manipulation with grippers~\citep{zhao2023aloha,chi2023diffusion,chi2024umi,liu2025factr,black2025pi0,kim2024openvla}. Policies for multi-fingered dexterous hands, on the other hand, remain brittle on long-horizon, contact-rich tasks such as tool use and in-hand manipulation~\citep{han2026dexhil,li2026handitl,zhu2026vlapost,hsieh2026dexscrew,atar2026articulatedtools,andrychowicz2020dexterous,chen2023visualdexterity}. Dataset aggregation (DAgger) mitigates the compounding of errors outside the demonstrated states by collecting human corrections at on-policy states~\citep{ross2011dagger,kelly2019hgdagger,celemin2022iilsurvey,spencer2022eil,hoque2021thriftydagger,luo2025hilserl,physicalintelligence2025pistar06,welte2025iildexterous,hoque2022fleetdagger}. For a dexterous hand, however, human correction is difficult to collect. The human must take control within an ongoing grasp and adjust only the failing joints. Feedback of the policy's action lets the human keep a correction close to the policy's behavior and avoid large motion strategy changes. Feedback of environment contact lets the human correct a hand in contact without disturbing the grasp. We present \emph{Dex-DAgger}%
, a system that makes such corrections remote and compliant. It combines remote compliant DAgger, an interactive imitation learning algorithm built on compliance control, with a kinematically matched 16-degree-of-freedom (DoF) active glove.

Existing correction interfaces fall into four categories. (i)~A \emph{takeover} transfers full control to the human~\citep{kelly2019hgdagger,han2026dexhil,zhu2026vlapost}. The transition is not smooth when the human's hand pose does not match the policy's command~\citep{han2026dexhil,li2026handitl}. (ii)~\emph{Kinesthetic compliant correction} keeps the policy running while the human pushes directly on the robot~\citep{xu2025crdagger,li2026redex,losey2022physical}, which does not readily command a hand's individual joints and potentially places the human in the camera views. (iii)~\emph{Remote shared control} blends the human's motion with the policy's action~\citep{wang2024dexcap,li2026handitl,smith2026blendagger,dragan2013policy}. (iv)~\emph{Reverse teleoperation} keeps an actuated leader synchronized with the robot during policy execution~\citep{wu2025robocopilot,xu2025hacts,he2026dittox,ai2026i3l}, so that the human's hand pose matches the policy's command at takeover. Of these, only kinesthetic correction conveys the policy's action during the correction, and only on the robot. What remains open for a multi-fingered hand is how to convey the policy's action and environment contact to a remote human during the correction.

Dex-DAgger addresses this question with three principles. \textbf{Compliant correction with two feedback torques:} during an intervention, the glove leads the robot hand while the policy keeps running. The glove impedance controller renders two virtual springs: one toward the policy's intention, one reflecting the robot's contact. The spring torques update continuously with position, so corrections stay smooth. \textbf{Synchronization to the policy target:} while the policy runs, its joint targets command the robot hand and the glove tracks them. An intervention therefore starts from the action being executed, with only a small command step. \textbf{Kinematic matching:} each of the glove's 16 actuated joints corresponds to one of the 22 joints of the target robot hand. Targets, commands, and torques are exchanged joint by joint without retargeting.
Together, these principles enable interventions while the hand performs dynamic motions or remains in contact with the object, as in in-hand rotation and tool use. To our knowledge, Dex-DAgger is the first system to perform compliant DAgger remotely, through a leader--follower interface, rather than kinesthetically on the robot~\citep{xu2025crdagger,li2026redex}: the running policy's action is rendered as a compliant force at the leader during the correction itself. In summary, our contributions are:
\begin{itemize}
 \item \textbf{Remote compliant DAgger}, in which the glove's compliance controller renders two torques. Policy-intention feedback lets corrections remain smooth deltas that keep the policy's strategy and can return toward it. The robot's contact torque provides feedback of environment contact.
 \item \textbf{A kinematically matched active glove}: its 16 joints are matched to 16 of the target robot hand's 22 joints,
 and it tracks the policy and renders joint torques.
 \item \textbf{DAgger for complex dexterous tasks}: six real-robot tasks spanning tool use, in-hand manipulation, and precise insertion. One round of 20 \emph{corrective episodes} per task raises the success rate on all nine criteria by 0.20 to 0.60 (Fig.~\ref{fig:results}), from 0.29 to 0.69 in average end-to-end success. It outperforms a matched quantity of demonstrations, passive corrections, and takeover DAgger.
\end{itemize}
\section{Related Work}
\subsection{Interactive Imitation Learning}
DAgger aggregates expert labels at the states the learner visits~\citep{ross2011dagger}. HG-DAgger lets a human expert decide when to intervene on a running policy, so that the expert labels only the states in which they take control~\citep{kelly2019hgdagger}. IWR and Sirius re-weight intervention samples in training~\citep{mandlekar2020iwr,liu2023sirius}, and LazyDAgger reduces the context switches between human and autonomous control~\citep{hoque2021lazydagger}. For dexterous hands, DexHiL intervenes on the arm and the hand of a vision-language-action policy and post-trains it with intervention-aware sampling~\citep{han2026dexhil}. A post-training pipeline for high-DoF hands includes a DAgger stage~\citep{zhu2026vlapost}. To avoid a jump at takeover, Hand-in-the-Loop blends the human's correction with the policy's execution~\citep{li2026handitl}. BlenDAgger blends the policy's and the demonstrator's actions during an intervention~\citep{smith2026blendagger}, and DexCap adds residual \mbox{corrections} from motion-capture gloves during rollouts~\citep{wang2024dexcap}. Closest to our work are corrections under compliance control while the policy keeps running. CR-DAgger collects delta corrections through a compliant handle on the robot, so that the human senses the policy's intention, and learns a compliant residual policy~\citep{xu2025crdagger}. ReDex lets a human correct the failing fingers of a dexterous hand under compliant control while a frozen base policy commands the others~\citep{li2026redex}. Both act on the robot itself. In contrast, Dex-DAgger renders the policy's intention remotely, as a joint-space impedance at a hand leader, and retrains on the aggregated data.

\subsection{Dexterous Teleoperation and Wearable Interfaces}
Vision-based systems and motion-capture gloves retarget human hand motion to robot commands~\citep{handa2019dexpilot,qin2023anyteleop,wang2024dexcap,meattini2023handmapping,sivakumar2022telekinesis}. Being passive, they can neither follow a running policy nor render a torque to the human. Leader devices represent the command physically, as a kinematic replica of the robot that the human moves~\citep{wu2024gello,zhao2023aloha,du2025mile}. For hands, DOGlove combines motion capture with force feedback at five DoF and haptic feedback at the fingertips~\citep{zhang2025doglove}. Wearable interfaces such as DexUMI, DexEXO, and DEXOP couple the human's hand to the robot's kinematics for demonstration collection~\citep{xu2025dexumi,zhu2026dexexo,fang2025dexop}. Closer to a joint-level match, DITTO co-designs a 7-DoF hand with a motorized exoskeleton whose actuators map one-to-one to the hand's, for handheld data collection and bilateral teleoperation~\citep{palacios2026ditto}. Its joint-matched exoskeleton is reported to outperform fingertip retargeting to the same hand in teleoperation. Tilde teleoperates a soft DeltaHand through a kinematically twinned leader, with which it collects DAgger corrections~\citep{si2024tilde}. In contrast, the active glove extends this match to 16 actuated joints of a dexterous hand, with linkages that place the flexion axes at the finger joints. A running policy can thus drive the glove and render torques joint by joint.

\subsection{Reverse Teleoperation and Force Feedback}
Bilateral teleoperation reflects the follower's forces to the leader~\citep{lawrence1993stability,wang2019forcefeedbackgloves,dong2025gex,hokayem2006bilateral}. FACTR relays the forces on a follower arm to its leader arm and trains policies that attend to them~\citep{liu2025factr}. RoboCopilot and HACTS reverse the leader--follower relationship during policy execution. Their leader arms stay synchronized with the robot's, and the human takes over from them~\citep{wu2025robocopilot,xu2025hacts}. DITTO-X brings this synchronization and joint-level force feedback to a hand exoskeleton~\citep{he2026dittox}. In these systems, the correction itself remains a takeover. Once the human takes control, the policy's action is no longer conveyed. Haptic shared control instead renders the guidance of the automation as forces that the human can overrule~\citep{abbink2012haptic,zeestraten2018programming}. CHG-DAgger brings such cooperative control to interactive imitation learning~\citep{takahashi2024chgdagger}. Its co-leader is coupled in position with the policy and the follower, which tracks the mean of the policy's and the human's motion. In contrast, Dex-DAgger keeps the policy in the correction. The glove renders the running policy's intention and the robot's contact torque through compliance control, while the human's command alone drives the robot hand.
\begin{figure}[t]
 \centering
 \includegraphics[width=\textwidth]{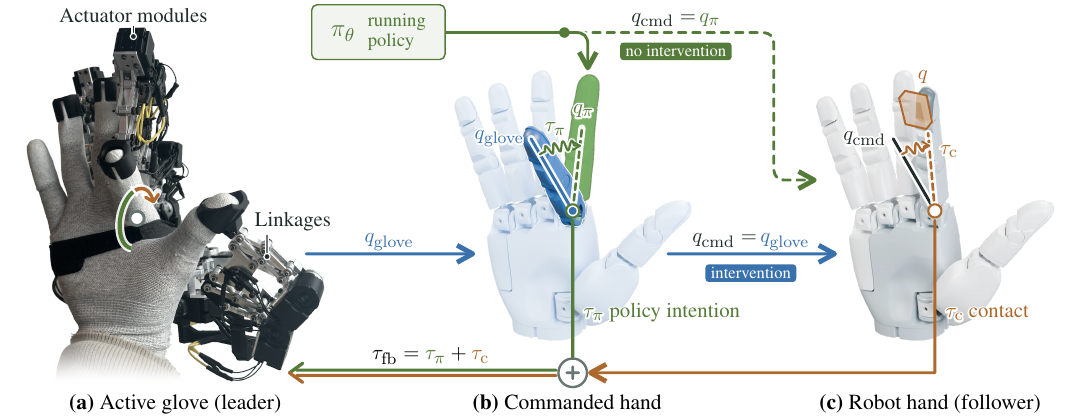}
 \caption{\textbf{Overview of Dex-DAgger.} (a)~During an intervention, the 16-DoF active glove worn by the human (leader) commands the robot hand. (b)~The commanded hand, $\qcmd=\qdemo$, with the policy target $\ap$. (c)~The robot hand (follower), stopped by an object at configuration $q$. The policy-intention feedback $\tau_\pi$ toward $\ap$ and the robot's contact torque $\tau_{\mathrm c}$ are then rendered at the glove joint as their sum $\tau_{\mathrm{fb}}$ (Eqs.~\eqref{eq:intention}--\eqref{eq:blend}). With no intervention, the policy's target commands the robot hand directly (dashed) and the glove tracks it. The CAD renders in (b) and (c) show one joint, the index finger's metacarpophalangeal (MCP) flexion, and the same law runs on all 16 glove joints. The glove does not command the hand's other six joints, five of the little finger and the thumb's metacarpophalangeal (MP) abduction.}
 \label{fig:overview}\label{fig:remote}
\end{figure}
\section{Dex-DAgger Method}
\label{sec:method}
Dex-DAgger comprises (i)~a manipulation policy that runs throughout collection, (ii)~a dexterous robot hand, and (iii)~a 16-DoF active glove worn by the human (Fig.~\ref{fig:overview}). During an intervention, the glove's compliance controller renders two feedback torques: policy-intention feedback and the robot's contact torque. The first is designed to keep the correction close to the running policy and to let it return toward the policy before hand-back, when the policy resumes. The corrective episodes are then aggregated with the initial demonstrations to retrain the policy. The glove's 16 actuated joints are kinematically matched to joints of the robot hand, and each can track a position target and render a torque (Sec.~\ref{sec:hardware}). All signals below are therefore exchanged joint by joint between the glove and the robot hand, without retargeting.

\subsection{Leader--Follower Command and Synchronization}
\label{sec:command}
\label{sec:modes}
\label{sec:sync}
All joint signals in this section are vectors in $\mathbb{R}^{16}$ with one entry per paired glove--robot joint, expressed in robot joint coordinates. We denote by
\begin{equation}
 \ap(t)=[\pi_\theta(o(t))]_{\mathrm{hand}}
 \label{eq:policy}
\end{equation}
the \emph{policy target}, i.e., the latest output of the policy $\pi_\theta$ for these joints given the observation $o(t)$, by $\qdemo(t)$ the glove's joint configuration, and by $q(t)$ the measured configuration of the robot joints. A control mode $m(t)\in\{0,1\}$ selects the source of the robot's command,
\begin{equation}
 \qcmd(t)=
 \begin{cases}
 \ap(t),&m=0\ \text{(policy execution)},\\
 \qdemo(t),&m=1\ \text{(intervention)}.
 \end{cases}
 \label{eq:command}
\end{equation}
During policy execution, the policy target commands the robot hand directly, and the glove's actuators track it without rendering a feedback torque. During an intervention, the \emph{glove command} $\qdemo$ drives the robot hand, and the human steers the glove against the two feedback torques of Secs.~\ref{sec:pull} and~\ref{sec:contact}. In both modes, the policy continues to compute $\ap$ from current observations. The glove controller runs at 100\,Hz.

Because the glove is synchronized to the policy target, the human's hand moves with the policy and an intervention starts from the command being executed. The glove tracks $\ap$ and not the robot's measured configuration $q$ because the two differ under contact. When an object stops a finger short of its command, the remaining difference presses the finger against the object. A glove that mirrored $q$ would command the configuration permitted by the object at the onset of an intervention and thereby release this pressure. A glove at $\ap$ instead takes over with the command unchanged.
\subsection{Policy-Intention Feedback}
\label{sec:pull}
During an intervention, the glove is governed by a joint-space compliance controller, implemented as an impedance controller~\citep{hogan1985impedance} that takes the glove's measured joint positions as input and outputs joint torques. It realizes a virtual spring--damper between the glove and the policy's current target,
\begin{equation}
 \tau_{\pi}=-Ke-D\dot e,\qquad e=\qdemo-\ap,
 \label{eq:intention}
\end{equation}
where $e$ is the \emph{error} between the glove command and the policy target, $\dot e=\dqdemo-\dap$ is its rate, and $K,D\in\mathbb{R}^{16\times16}$ are the virtual stiffness and damping. We refer to $\tau_\pi$ as the \emph{policy-intention feedback}. The stiffness term produces a restoring torque that grows with this error. This torque conveys the policy's intended action to the human haptically. The human sets the magnitude of a correction through the effort applied against it. The damping term acts on the velocity relative to the policy target and therefore does not resist motion that follows the policy. Because the policy keeps running during the intervention, the equilibrium of the virtual spring follows the policy's present target as the corrected robot reaches new states. As in CR-DAgger~\citep{xu2025crdagger}, and in contrast to a takeover, this compliance is designed to keep each correction small and smooth relative to the policy. Unlike in CR-DAgger, it is rendered in joint space at a remote leader, not at the robot.

\begin{figure}[t]
 \centering
 \includegraphics{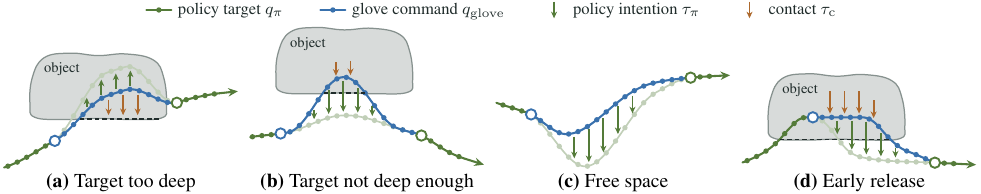}
 \caption{\textbf{Four examples of corrections (schematic).}
 While the policy commands the robot hand ($m=0$), the glove tracks the policy target $\ap$. During a correction ($m=1$), the human steers the glove command against the two feedback torques, drawn as arrows, while the policy target (faded) keeps running. In (a), the policy-intention feedback $\tau_\pi$ and the contact torque $\tau_{\mathrm c}$ oppose each other. In (b) and (d), both oppose the correction. In (c), only $\tau_\pi$ is rendered. Rings mark the start of each intervention (blue) and the hand-back (green). The command returns toward $\ap$ before each hand-back.}
 \label{fig:follow}
\end{figure}
\subsection{Contact Feedback}
\label{sec:contact}
The second torque, $\tau_{\mathrm c}\in\mathbb{R}^{16}$, is the \emph{robot's contact torque}, which reflects the robot's contact with the environment to the human. The same compliance controller renders it from joint positions alone, as a second virtual spring between the robot's command and its measured configuration,
\begin{equation}
 \tau_{\mathrm c}=-K_{\mathrm c}(\qcmd-q),
 \label{eq:spring}
\end{equation}
where $K_{\mathrm c}\in\mathbb{R}^{16\times16}$ is the stiffness of the reflection. In free space, the robot hand tracks its command and $\tau_{\mathrm c}$ vanishes. A small position deadband rejects the tracking error of free-space motion. When an object stops a finger short of its command, this difference grows and the glove renders a torque that opposes further motion into the contact (Fig.~\ref{fig:remote}(c)). This feedback requires no contact detection. The torque rises smoothly from zero as the command moves past the object's surface. The glove joint is not blocked, so the human can flex it further. The command then moves deeper into the object while the robot finger remains at its surface, so the robot hand presses harder and $\tau_{\mathrm c}$ grows in proportion.

\subsection{\texorpdfstring{Feedback Blending}{Feedback Blending}}
\label{sec:blend}
The feedback torque rendered at the glove is
\begin{equation}
 \tau_{\mathrm{fb}}=
 \begin{cases}
 0,&m=0,\\
 \tau_\pi+\tau_{\mathrm c}=-Ke-D\dot e+\tau_{\mathrm c},&m=1.
 \end{cases}
 \label{eq:blend}
\end{equation}
In the example of Fig.~\ref{fig:remote}, the glove commands 45$^\circ$, the policy target is 0$^\circ$, and an object stops the robot index at 20$^\circ$. Both torques then oppose further flexion, and their sum is rendered at the joint. During an intervention the robot receives $\qcmd=\qdemo$, so the feedback torques shape the command through the motion of the glove under the human's hand. In contact, the robot's contact torque persists even at $e\approx0$, so that the human can hold a grasp at the policy target while the contact remains rendered. The gains $K$, $D$, and $K_{\mathrm c}$ are set for each human operator, to their preference and strength, so no fixed values are reported. During an intervention, $K$ and $D$ are about 60\% of the gains used to track the policy target. The glove thus returns toward the policy target unless the human actively resists, yet the human can overcome the feedback to correct. When an intervention begins, the gains are ramped down from the tracking values to these values over 0.66\,s, so the glove softens gradually and control passes smoothly to the human.

\begin{figure}[t]
 \centering
 \includegraphics[width=\textwidth]{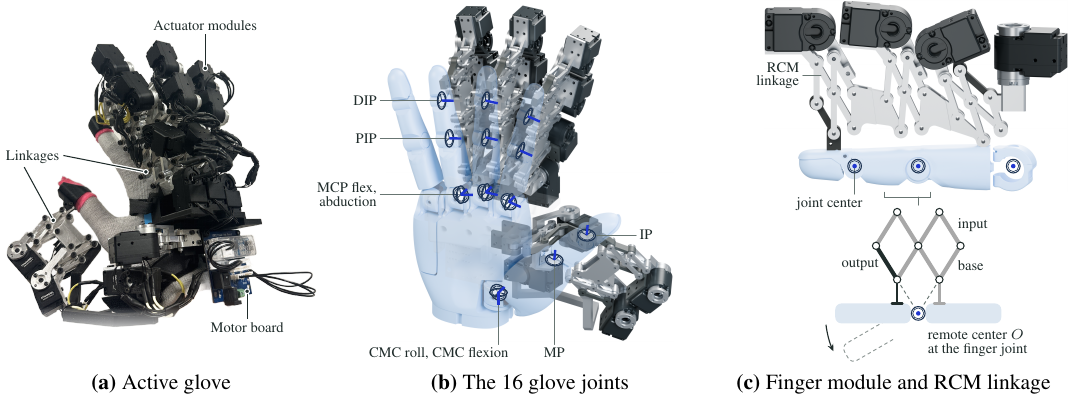}
 \caption{\textbf{Active glove design.} (a)~Photograph of the active glove. (b)~The 16 glove joints on a CAD render of the glove over the SharpaWave robot hand (pale-blue overlay), each marked at its center of rotation by a ring with the joint axis in blue. Two joints that share a center have two axes. (c)~CAD render of the index finger module, whose flexion joints are driven through RCM linkages above the finger. Below it, a schematic of one linkage, which turns its output link about a remote center $O$ at the finger joint. MCP, PIP, and DIP are a finger's metacarpophalangeal and proximal and distal interphalangeal joints. CMC, MP, and IP are the thumb's carpometacarpal, metacarpophalangeal, and interphalangeal joints.}
 \label{fig:glove}
\end{figure}
\subsection{Hand-Back}
\label{sec:transitions}
The robot's command changes its source at both ends of an intervention (Eq.~\eqref{eq:command}) and steps by the error $e$. When an intervention begins, $e$ is the glove's tracking error, which synchronization is designed to keep small. At hand-back, it is the correction's residual. Because $\tau_\pi$ restores the command toward the running policy, the human can let the glove command return toward $\ap$ before hand-back. The policy then resumes at a small error $e$ (Figs.~\ref{fig:follow} and~\ref{fig:screwing}(b)). Human operators are instructed to ease off gradually and to hand control back only once the policy-intention feedback has subsided. The glove command and the policy target then agree. A takeover provides no such restoring torque and can leave a \emph{gap} between the human's command and the policy target. The robot's command must traverse this gap when the policy resumes (Fig.~\ref{fig:screwing}). Such a step matters most when the object is supported only by the fingers, as in in-hand rotation, where it can dislodge the object.

\nocite{sharpa2026wave}%
\begin{dexwraptable}
 \caption{Active glove hardware}
 \label{tab:glove}
 \centering
 \footnotesize
 \begin{tabular}{@{}ll@{}}
  \toprule
  Actuated joints & 16: thumb, index, middle, ring (4 each)\\
  Matched robot hand & SharpaWave, 16 of its 22 joints\\
  Flexion transmission & RCM linkages\\
  Mass & $\approx$900\,g\\
  Actuators & 16 $\times$ DYNAMIXEL XM335-T323-T~\citep{robotis2026xm335}\\
  Interface & U2D2, U2D2 Power Hub Board\\
  Servo bus & TTL, 4\,Mbaud\\
  Compliance control & impedance, at the joints\\
  Controller rate & 100\,Hz\\
  Rendered feedback & policy intention $\tau_\pi$, contact $\tau_{\mathrm c}$\\
  \bottomrule
 \end{tabular}
\end{dexwraptable}
\par\ifdim\dimexpr\pagegoal-\pagetotal\relax<175pt\relax\newpage\fi
\subsection{Active Glove}
\label{sec:hardware}
\label{sec:matching}
The glove (Fig.~\ref{fig:glove}(a)) is designed for a specific target robot hand, the 22-DoF SharpaWave~\citep{sharpa2026wave}. It actuates the thumb, index, middle, and ring fingers with four joints each, labeled in Fig.~\ref{fig:glove}(b). The flexion joints are driven through remote-center-of-motion (RCM) linkages mounted above the fingers (Fig.~\ref{fig:glove}(c)), which rotate their output links about remote centers at the finger joints. Each joint is driven by its own servo (Table~\ref{tab:glove}), so that every joint can both track a position target and render a commanded torque. The six joints that the glove does not cover (Fig.~\ref{fig:overview}) take no part in a correction.

The glove is \textbf{kinematically matched} to the target robot hand. Each of its 16 joints corresponds to exactly one of the hand's 22 joints. The RCM linkages are designed so that the flexion joints of the glove and of the robot hand share their centers of rotation. This correspondence lets a single joint vector serve the policy, the human, and the feedback, with three consequences for correction. First, the policy's joint targets become the glove's servo setpoints through a fixed joint map (Sec.~\ref{sec:command}), without retargeting. The map accounts for the different ordering of finger abduction and metacarpophalangeal (MCP) flexion in the two kinematic chains. A synchronized glove is thereby designed to hold the human's finger joints, and not only the fingertips, in the posture of the robot hand.
Second, the feedback torques are rendered joint by joint in the same coordinates (Sec.~\ref{sec:blend}). A joint thus returns to the policy target in free space when the human does not act on it. Third, the recorded command is a joint vector in the policy's own action space and serves as the action label without conversion. Together, they let the human adjust part of a grasp, such as the placement of a single finger, without first reproducing the pose of the whole hand.

\begin{figure}[t]
 \centering
 \includegraphics[width=\textwidth]{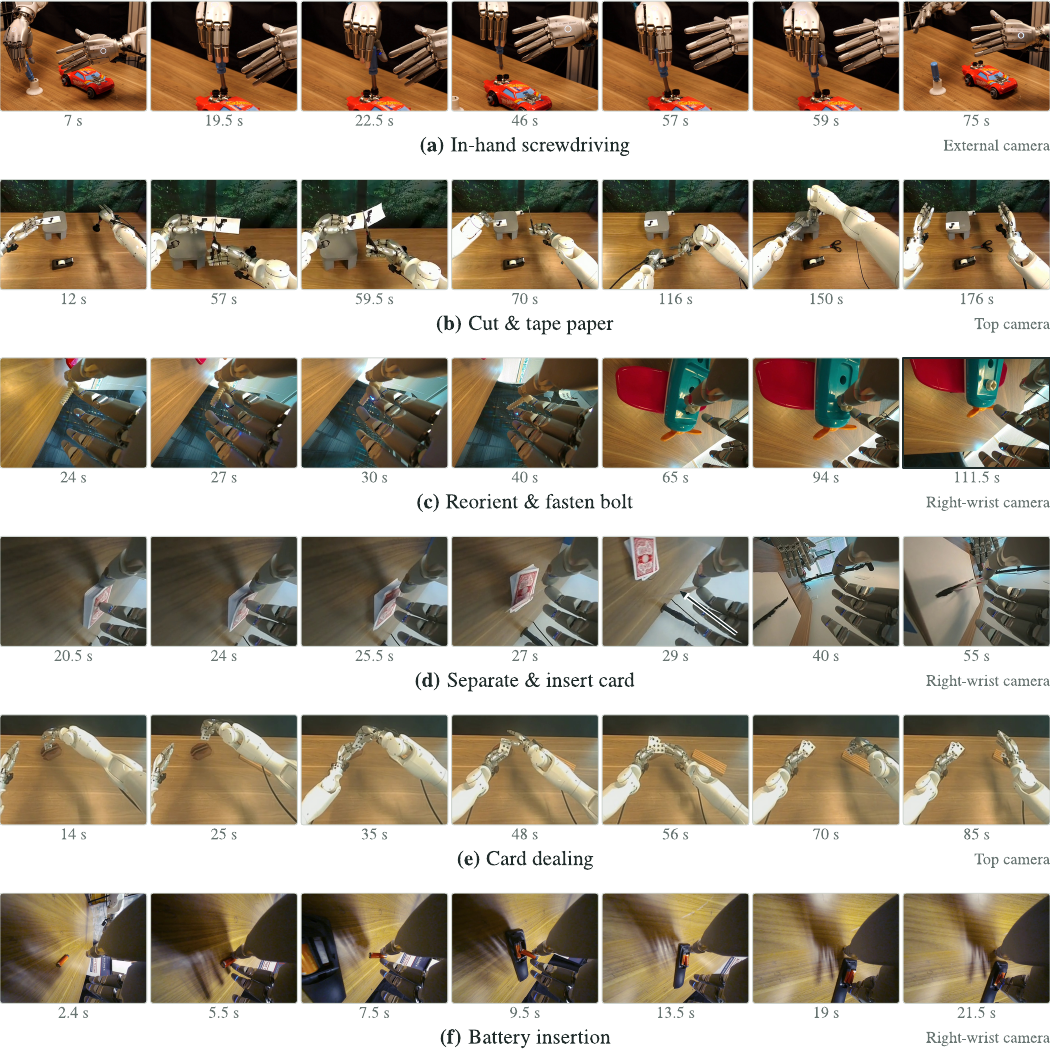}
 \caption{\textbf{Rollouts of the Dex-DAgger policy.} Frames from successful rollouts with their recording timestamps: (a)~\emph{In-hand screwdriving}, in which the tool is taken from its stand, turned in hand on two screws, and returned, (b)~\emph{Cut \& tape paper}, (c)~\emph{Reorient \& fasten bolt}, with the in-hand rotation and the screwing of one rollout, ending with the seated bolt after the fingers release (framed), (d)~\emph{Separate \& insert card}, sampled densely around the shuffle that sheds the extra cards, (e)~\emph{Card dealing}, and (f)~\emph{Battery insertion}. The arrow in (d) marks the single card that remains in hand.}
 \label{fig:rollouts}
\end{figure}
\begin{dexwrapblock}
\begin{minipage}{\columnwidth}
\small\raggedright
\refstepcounter{controlalgorithm}\label{alg:correction}
\hrule\smallskip
\textbf{Algorithm \thecontrolalgorithm: Dex-DAgger (one collection rollout)}
\smallskip\hrule\smallskip
\textbf{Inputs:} base policy $\pi_\theta$ with $\theta=\theta_0$ fixed during collection, gains $K,D,K_{\mathrm c}$.\par
\textbf{Initialize:} rollout buffer $\mathcal{B}\leftarrow\varnothing$.\par
\begin{tabularx}{\linewidth}{@{}r@{\quad}>{\raggedright\arraybackslash}X@{}}
1 & \textbf{While} the collection rollout is active:\\
2 & Read the observation $o$, the glove command $\qdemo$, the robot's joint configuration $q$, and the mode $m$.\\
3 & Update the policy target $\ap$ on each new policy output.\\
4 & \textbf{If} $m=0$: set $\qcmd=\ap$, track $\ap$ with the glove, and render $\tau_{\mathrm{fb}}=0$.\\
5 & \textbf{Else}: set $\qcmd=\qdemo$, compute $e$, $\dot e$, and the contact torque $\tau_{\mathrm c}$, and render $\tau_{\mathrm{fb}}=\tau_\pi+\tau_{\mathrm c}$ (Eq.~\eqref{eq:blend}).\\
6 & Send $\qcmd$ to the robot hand.\\
7 & Append $o$ and the action label $\qcmd$ to $\mathcal B$.\\
\end{tabularx}
\textbf{At rollout end:} add the episode to $\Dcorr$ (Sec.~\ref{sec:labels}).\par
\textbf{After the round:} retrain the policy on $\Dzero\cup\Dcorr$ (Eq.~\eqref{eq:learning}).\par
\smallskip\hrule
\end{minipage}
\end{dexwrapblock}
\par\ifdim\dimexpr\pagegoal-\pagetotal\relax<230pt\relax\newpage\fi
\subsection{Corrective Data and Retraining}
\label{sec:learning}
\label{sec:collection}
\label{sec:labels}
\label{sec:training}
Algorithm~\ref{alg:correction} summarizes one collection rollout. When the base policy begins to fail, the human presses a button to intervene, corrects the hand through the glove, and presses the button again to hand control back. Interventions are possible while the hand is in contact with the object, including during an in-hand rotation. Corrections act on the hand only, not on the arm, to study dexterous-hand DAgger in isolation. The policy continues to command the little finger and the rest of the robot. The robot thumb's MP abduction joint holds its last commanded angle. We refer to a stored collection rollout as an episode and to an evaluation rollout as a trial. Each corrective episode stores the observation with the robot's command $\qcmd$ as the action label (Eq.~\eqref{eq:command}). During a correction, this label is the glove command, including under contact, as the error between command and state produces the contact force~\citep{zhao2023aloha}. In one recorded corrective episode of \emph{In-hand screwdriving}, ten corrections of 2 to 9\,s each cover 40\,s of 135\,s (30\%).

After the collection round, the corrective episodes $\Dcorr$ are aggregated with the initial teleoperated demonstrations $\Dzero$. The policy is then retrained by imitation learning,
\begin{equation}
 \theta_1\in\arg\min_\theta
 \mathbb{E}_{(o,a)\sim p_w(\Dzero\cup\Dcorr)}
 [\ell(\pi_\theta(o),a)],
 \label{eq:learning}
\end{equation}
where $\theta_1$ denotes the parameters after the round, $\ell$ the imitation loss, $a$ the recorded action label, and $p_w$ a sampler. Relative to the steps of the initial demonstrations, it weights the steps inside intervention windows by 4 and the policy-executed steps of corrective episodes by 0.5. The factor of 4 follows CR-DAgger, which samples a fixed period after the start of an intervention four times as often~\citep{xu2025crdagger}. We apply it to the whole intervention window. The lower weight on policy-executed steps follows the re-weighting of intervention and non-intervention samples in IWR and Sirius~\citep{mandlekar2020iwr,liu2023sirius}. In our experiments, the base policy $\pi_\theta$ is GR00T~2, a world-action model~\citep{nvidia2026gr00t2}, post-trained on $\Dzero$ for each task. One round adds 20 corrective episodes per task (Sec.~\ref{sec:methods}). All compared policies use the same training recipe.
\section{Experiments}
\label{sec:experiments}
Our experiments are designed to answer four questions. (i) Does one round of Dex-DAgger corrections improve a base policy? (ii) Does the same number of additional demonstrations yield a comparable gain? (iii) How do corrections with the active glove compare with corrections collected with a passive glove, which provides neither synchronization nor force feedback? (iv) Does remote compliant correction improve the policy more than takeover correction? All experiments are conducted on a Tianji Marvin M6 dual-arm robot equipped with two SharpaWave hands.

\subsection{Tasks}
\label{sec:tasks}
We consider six real-robot tasks that span tool use, in-hand manipulation, and precise insertion (Fig.~\ref{fig:rollouts}).

\noindent\textbf{In-hand screwdriving:} The robot takes a screwdriver from its stand, tightens two screws on a toy car by rotating the tool in hand, and returns the screwdriver to the stand. The screwdriver is supported only by the fingers, which must maintain contact throughout the rotation to keep the tool from falling. This task stresses the hand-back. When the policy resumes, a step in the hand command can dislodge an unsupported tool or drive the hand out of the training distribution. %
The task is scored on two criteria, one per screw (\emph{screw 1} and \emph{screw 2}). A screw counts as a success if the tip of the screwdriver is inserted into the head of the screw and the screw is then tightened until less than one thread remains.

\noindent\textbf{Cut \& tape paper:} One hand holds a paper strip while the other cuts off a piece with scissors, and the piece is then taped onto a block. Cutting is scored as a piece being cut off the paper strip and taping as the cut piece being taped onto the block, as two separate criteria.

\noindent\textbf{Reorient \& fasten bolt:} The robot reorients a bolt in hand, seats it in a toy airplane, and screws it in. It is scored on two criteria: \emph{IHR + insertion} (IHR: in-hand rotation), its first stage, and \emph{fasten}, the end-to-end success, which also requires the screwing. The second stage is additionally scored on its own, starting from an inserted bolt (\emph{screwing only}, Fig.~\ref{fig:screwing}(c)).

\noindent\textbf{Separate \& insert card:} The robot picks up cards from a deck, shuffles off any extra cards so that exactly one remains in hand, and slides that card through a slot in a box. Success requires exactly one card to be inserted.

\noindent\textbf{Card dealing:} One hand supports the deck while the other fans the cards, separates one, and deals it onto the table. Grasping or dealing several cards at once counts as a failure.

\noindent\textbf{Battery insertion:} The robot picks up a battery from the table, places it on a battery compartment, and presses it in. Success requires the battery to be seated in the compartment.

\subsection{Compared Methods and Evaluation Protocol}
\label{sec:methods}
\noindent\textbf{Base policy:} GR00T~2 post-trained on the initial demonstrations of each task: 80 episodes for \emph{In-hand screwdriving} and 50 for each of the other tasks. The demonstrations are collected by conventional teleoperation without the active glove.

\noindent\textbf{Dex-DAgger (ours):} One round of remote compliant DAgger adds 20 corrective episodes per task (Sec.~\ref{sec:training}).

\noindent\textbf{Matched quantity:} The corrective episodes are replaced by the same number of additional teleoperated demonstrations, so that the quantity of data is matched.

\begin{figure}[t]
 \centering
 \includegraphics[width=\textwidth]{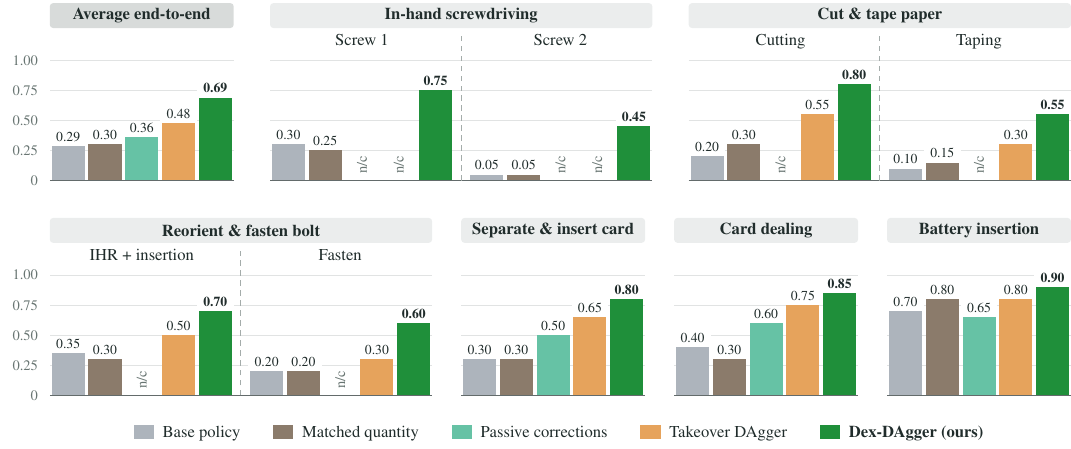}
 \caption{\textbf{Policy success rates.} End-to-end success rate of each method on the nine criteria of the six tasks, 20 trials per bar, ten with each of two inference seeds, and its average over the six tasks (each task's last criterion), in which a task without a rate (n/c) counts at the higher of the base-policy and matched-quantity rates. IHR: in-hand rotation. n/c: corrections not collectable (Sec.~\ref{sec:methods}). Screwing only is reported in Fig.~\ref{fig:screwing}(c).}
 \label{fig:results}
 \dexresultsguard
\end{figure}

\noindent\textbf{Passive corrections:} Corrections are collected with the active glove with all its actuators switched off, which emulates a passive motion-capture glove. This glove provides neither synchronization nor force feedback. It keeps the joint map of the active glove and commands the same joints, so that retargeting is not a factor in the comparison. We tested two mappings from the glove to the robot hand. With absolute positions, the robot hand jumps when the intervention begins, because the human's hand and the robot hand do not match. This jump often perturbs the scene. With relative positions, the correction starts wherever the human's hand happens to be within its limited workspace. The human can then reach the end of this range at a pose that is unsuitable for the robot hand, from which it cannot, for example, close a pinch. For the more dexterous tasks, \emph{Reorient \& fasten bolt} and \emph{Cut \& tape paper}, usable corrections could not be collected with either mapping. Three expert human operators attempted them for about an hour without a single successful corrective rollout (n/c in Fig.~\ref{fig:results}). Nor could usable passive corrections be collected on \emph{In-hand screwdriving}. This condition is therefore evaluated on \emph{Separate \& insert card}, \emph{Card dealing}, and \emph{Battery insertion}.

\noindent\textbf{Takeover DAgger:} Corrections are collected by takeover, the conventional form of intervention in human-in-the-loop DAgger~\citep{kelly2019hgdagger}. Once the human intervenes, their command replaces the policy's target and the policy plays no part in the correction ($\tau_\pi=0$). To provide this baseline with every other advantage of our system, we collect it on the same active glove. The glove is synchronized to the policy before the takeover and renders the robot's contact torque. Takeover from a synchronized leader is also how reverse-teleoperation systems intervene~\citep{wu2025robocopilot,xu2025hacts,he2026dittox}. The comparison therefore contrasts two ways of correcting and not two devices: takeover and remote compliant correction, which renders the policy's intention throughout the correction. On \emph{In-hand screwdriving}, usable takeover corrections could not be collected (n/c in Fig.~\ref{fig:results}). At hand-back, the human's command differs from the policy's target, and the resulting command step dislodges the tool or drives the hand out of the training distribution.

Passive corrections and takeover DAgger are trained with the same sampling weights as Dex-DAgger (Sec.~\ref{sec:training}). The demonstrations added for the matched-quantity baseline are weighted like the initial demonstrations.
Each evaluation follows the protocol of the dexterous-hand post-training benchmark of GR00T~2~\citep{nvidia2026gr00t2} and comprises 20 trials, 10 with each of two random seeds of the policy's inference. Fig.~\ref{fig:results} reports the resulting success rates and, for each method, the average end-to-end success rate over the six tasks. In this average, each task counts by its last criterion. A task without a rate counts at the higher of the base-policy and matched-quantity rates.
\section{Results}
\label{sec:results}
\subsection{Effect of One Correction Round}
As shown in Fig.~\ref{fig:results}, one round of Dex-DAgger corrections improves the success rate of the base policy on all nine criteria. The gain is at least 0.20 on every criterion and reaches 0.60 on cutting. The average end-to-end success rate rises from 0.29 to 0.69. These results suggest that a single round of 20 corrective episodes per task is sufficient to substantially improve a dexterous policy on all six tasks.

\subsection{Comparison with a Matched Quantity of Demonstrations}
With the same number of demonstrations instead of corrections, the success rate stays close to that of the base policy. This policy and the Dex-DAgger policy are trained on the same number of episodes per task, the initial demonstrations and 20 added episodes. The matched-quantity policy remains within 0.10 of the base policy on every criterion and in average end-to-end success (0.30 against 0.29). It scores 0.10 to 0.55 below Dex-DAgger. These results suggest that corrections collected at the states the policy reaches are more informative than the same number of new demonstrations.

\subsection{Comparison with Passive Corrections}
Passive corrections yield a gain of 0.20 over the base policy on \emph{Separate \& insert card} and on \emph{Card dealing}, against 0.50 and 0.45 for Dex-DAgger. Dex-DAgger succeeds in 33 of 40 trials on these two criteria against 22 for passive corrections. On \emph{Battery insertion}, passive corrections do not improve the base policy (0.65 against 0.70), whereas Dex-DAgger reaches 0.90. We attribute this to the mismatch between the glove and the robot hand when an intervention begins and between the human's command and the policy at hand-back. Both mismatches are three to four times larger than with Dex-DAgger (Table~\ref{tab:handback}) and likely add noise to the corrective data. Moreover, Dex-DAgger collected corrective episodes on all six tasks. With the passive glove, usable corrections could not be collected for \emph{In-hand screwdriving}, \emph{Reorient \& fasten bolt}, or \emph{Cut \& tape paper} (Sec.~\ref{sec:methods}). These results suggest that an active glove with synchronization and force feedback yields more useful corrections than a glove with neither. They also suggest that it makes corrections collectable on tasks where they could not be collected with the passive glove.

\begin{figure}[t]
 \centering
 \includegraphics[width=\textwidth]{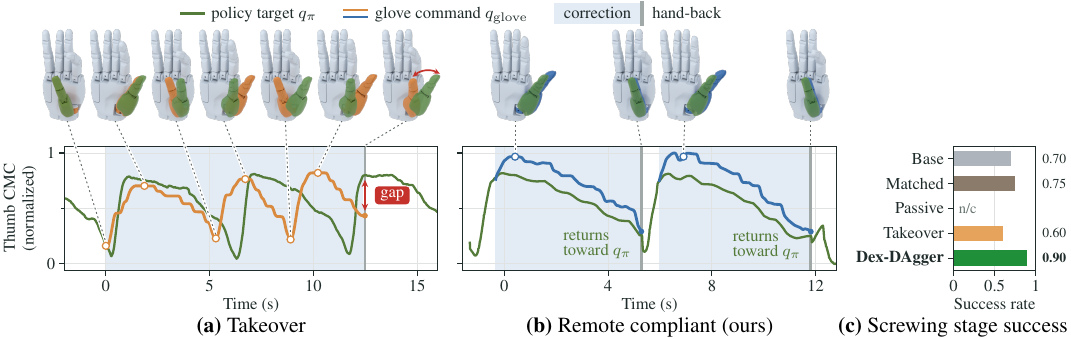}
 \caption{\textbf{Takeover and compliant correction of a screwing motion.} The policy target is the thumb CMC command recorded in a \emph{Reorient \& fasten bolt} policy rollout (two excerpts, normalized), and the glove commands from the same rollout are overlaid for comparison. (a)~In a takeover the human screws with their own turns, one more than the policy, and leaves a gap at hand-back. (b)~Two remote compliant corrections: each starts as the joint begins a turn, enlarges the policy's own turn, and returns to the policy target, up to a small residual, before hand-back. (c)~Success rate on screwing only, from an inserted bolt (20 trials each): only takeover DAgger is below the base policy. The hands show the thumb at the glove command (orange, blue) and policy target (green).}
 \label{fig:screwing}
\end{figure}
\subsection{Comparison with Takeover DAgger}
\label{sec:takeover-results}
Takeover DAgger is collected on the same active glove, with the same synchronization and contact torque (Sec.~\ref{sec:methods}). The two methods are thus compared on equal hardware. What separates them is how a correction is made: in a takeover, the human's command replaces the policy's. In a remote compliant correction, the human corrects around the policy's intention, which the glove renders throughout. On the seven criteria for which takeover corrections could be collected, Dex-DAgger scores 0.10 to 0.30 higher on every one. It succeeds in 104 of 140 trials against 77 for takeover DAgger. These results suggest that remote compliant correction yields more useful corrective data than takeover.

The screwing stage of \emph{Reorient \& fasten bolt} is also scored on its own, from an inserted bolt (Fig.~\ref{fig:screwing}(c)). Notably, takeover DAgger degrades the policy on this stage relative to the base policy (0.60 against 0.70), whereas Dex-DAgger reaches 0.90. A closer inspection shows that the takeover corrections introduce a different strategy. Once in control, the human completes the screwing motion with their own turns instead of the policy's, as illustrated in Fig.~\ref{fig:screwing}(a). We attribute the degradation to this change of strategy, which is likely too large to be learned from 20 corrective episodes, and to the gap it leaves at hand-back. The same explanation is consistent with cutting and taping, the other precise criteria, where the difference is 0.25 on each. In a remote compliant correction, by contrast, the virtual spring keeps the human on the policy's own turns, which are enlarged where the policy falls short. Each correction returns toward the policy before hand-back (Fig.~\ref{fig:screwing}(b)). The measured error at hand-back is about three times smaller than after a takeover (Sec.~\ref{sec:handback}). On \emph{In-hand screwdriving}, the tool is supported only by the fingers. Takeover corrections could not be collected at all on this task, because the step at hand-back dislodges the tool (Sec.~\ref{sec:methods}). Remote compliant correction, in contrast, raises the success rate from 0.30 to 0.75 on the first screw and from 0.05 to 0.45 on the second.

\begin{dexwraptable}
 \caption{Error at intervention start and hand-back}
 \label{tab:handback}
 \centering
 \footnotesize
 \setlength{\tabcolsep}{4.2pt}%
 \begin{tabular}{@{}lccc@{}}
  \toprule
  & Start of intervention & \multicolumn{2}{c}{Hand-back}\\
  \cmidrule(lr){2-2}\cmidrule(l){3-4}
  Method & RMS error & RMS error & Per-joint error\\[-1.5pt]
  & (deg) & (deg) & (min--max, deg)\\
  \midrule
  \multicolumn{4}{@{}l}{\emph{All 22 joints of the robot hand}}\\
  Passive corrections & $5.31 \pm 1.22$ & $10.33 \pm 1.44$ & 0--32.23\\
  Takeover DAgger & $1.23 \pm 0.27$ & $10.12 \pm 1.59$ & 0--47.12\\
  Dex-DAgger (ours) & $1.32 \pm 0.48$ & $\mathbf{3.19 \pm 0.52}$ & 0--11.05\\
  \addlinespace
  \multicolumn{4}{@{}l}{\emph{16 joints actuated by the glove}}\\
  Passive corrections & $6.23 \pm 1.43$ & $12.11 \pm 1.69$ & 0.041--32.23\\
  Takeover DAgger & $1.44 \pm 0.32$ & $11.87 \pm 1.87$ & 0.042--47.12\\
  Dex-DAgger (ours) & $1.54 \pm 0.56$ & $\mathbf{3.74 \pm 0.61}$ & 0.033--11.05\\
  \bottomrule
 \end{tabular}

 \vspace{3pt}
 \parbox{\columnwidth}{\footnotesize Error between the command and the policy target, RMS over the joints named, in degrees. Mean~$\pm$~SD over five human operators.}
\end{dexwraptable}
\par\ifdim\dimexpr\pagegoal-\pagetotal\relax<250pt\relax\newpage\fi
\subsection{Error at Hand-Back and Intervention Start}
\label{sec:handback}
We further measure the error between the glove command and the policy target at the start of an intervention and at hand-back, where the robot's command steps by $e$ (Sec.~\ref{sec:transitions}). We measure it in corrective episodes of an isolated study on a screwing task, with $5$ different human operators over $5$ episodes each. We report its root-mean-square (RMS) value over all 22 joints of the robot hand, including the six that the glove does not control, since a step on any joint can disturb the grasp. It tests the two design principles of Sec.~\ref{sec:transitions} directly.

As shown in Table~\ref{tab:handback}, the start of an intervention distinguishes the synchronized glove from the passive one. Both methods collected on the synchronized active glove begin within about $1.3^\circ$ of the policy target. Passive corrections lack synchronization and begin at $5.31^\circ$, a step four times larger.

Hand-back, in turn, distinguishes the two ways of correcting. Dex-DAgger hands back at $3.19^\circ$. Takeover DAgger, on the same glove and from the same start, hands back at $10.12^\circ$. This step is three times larger and as large as that of passive corrections ($10.33^\circ$). Over the 16 joints actuated by the glove alone, where the human controls the hand-back, Dex-DAgger hands back at $3.74^\circ$, against $11.87^\circ$ and $12.11^\circ$. For the single joint with the largest error, the step is $11.05^\circ$ with Dex-DAgger, against $47.12^\circ$ and $32.23^\circ$. This difference is large relative to the spread across human operators (Table~\ref{tab:handback}).

These results suggest that Dex-DAgger is the only one of the three methods that keeps both command steps small. Synchronization appears to limit the step when an intervention begins. The policy-intention feedback appears to limit it at hand-back. This is consistent with Sec.~\ref{sec:methods}, where the step at hand-back prevented takeover corrections on \emph{In-hand screwdriving}. The jump at the start of an intervention likewise perturbed the scene with the passive glove. %
Although the glove does not command the MP abduction joint of the robot hand's thumb, the policy keeps this joint nearly constant. With Dex-DAgger, its command steps by only $0.42^\circ$ on average when it is released at hand-back.

\subsection{Task-Level Analysis}
We describe, for each task, the main failures of the base policy and how the corrections address them (rollouts in Fig.~\ref{fig:rollouts}).
\textbf{In-hand screwdriving:} The grasp is often unstable after a turn, and the corrections restabilize or regrasp the screwdriver before the next one.
\textbf{Cut \& tape paper:} The handle of the scissors fits only two fingers and leaves space around them, so the scissors slip out when force is applied incorrectly. The corrections spread the index and middle fingers to hold them firmly, which yields the largest gain of the nine criteria. In taping, the pinch is often too weak or the tape is pressed onto the paper poorly. The corrections shift the pinch toward the side of the index finger, which offers more contact area, and add a short sliding motion that transfers the tape securely.
\textbf{Reorient \& fasten bolt:} The middle finger can under-rotate the bolt in hand, and an imperfectly seated bolt leaves the screwing motion off center. The corrections adjust the starting position of the fingers for screwing, and Dex-DAgger is the only method that improves both stages (Fig.~\ref{fig:screwing}(c)).
\textbf{Separate \& insert card:} The base policy drives the thumb into the stack and pinches, which often takes several cards. The corrections add a slight thumb rotation and a shuffling motion that separate a single card reliably, and a small motion of the index finger and thumb that corrects the card's angle at insertion.
\textbf{Card dealing:} The thumb sometimes pushes too hard while fanning, which drops cards, or several cards are taken at once.
\textbf{Battery insertion:} The base policy already succeeds in 0.70 of its trials and sometimes presses the battery down at a slightly wrong angle. Additional data from most methods appears to help.

In each case, the correction is a small change of finger placement or motion at the state where the base policy fails. Overall, Dex-DAgger achieves the highest success rate of all methods on all nine criteria.
\section{Limitations}
\label{sec:discussion}
Dex-DAgger has several limitations. Our evaluation covers a single round of corrections on six tasks with 20 trials per condition, on one robot and one policy class. The comparisons are matched in the number of collected episodes and not in human time. Remote compliant correction is designed for corrections that remain close to the policy's behavior. A failure that calls for a completely different strategy must be corrected against the policy-intention feedback. We do not study how its stiffness trades adherence to the policy against the freedom to correct. The contact torque is rendered from joint positions alone. It therefore does not convey to the human a contact that does not displace a joint from its command. Finally, the glove is matched to one robot hand, so that a different hand requires a new matched design. It does not cover the little finger or the thumb's MP abduction. Corrections act on the hand only, while the policy continues to command the rest of the robot.
\section{Conclusion}
We presented \textbf{Dex-DAgger}, a remote compliant DAgger system for dexterous robot hands. During an intervention, a kinematically matched 16-DoF active glove commands the robot hand while the policy keeps running. Its compliance controller renders policy-intention feedback and the robot's contact torque, which keeps each correction close to the running policy. On six real-robot tasks spanning tool use, in-hand manipulation, and precise insertion, one round of 20 corrective episodes per task raised the success rate on all nine criteria by 0.20 to 0.60. Dex-DAgger outperformed a matched quantity of demonstrations, passive corrections, and takeover DAgger. These results demonstrate that remote compliant correction and a kinematically matched active glove together enable correction-based learning for long-horizon, highly dexterous manipulation. In future work, we will scale up Dex-DAgger to a larger range and quantity of tasks and extend our design to different robot hands. The hardware design and the code will be released on the project website.
\section*{Acknowledgments}
This work was done during Alvin Zhu's internship at the NVIDIA GEAR Lab, in collaboration with UC Berkeley. We thank Ruijie Zheng, Dantong Niu, Kevin Lin, Dejun Guo, Yuvan Sharma, Zhuoyang Liu, Chuizheng Kong, Minyoung Hwang, Yulong Li, Aileen Liao, Zhenyang Chen, Seungjae Lee, Gloria Whang, and Aaron Fielden for constructive discussions and technical support. We thank Taha Haboub, Christian Soto, Christopher Olivares, Maynor Padilla Lopez, Lily Jiang, and Shivani Srinivasan for real-robot operation, data collection, and evaluation. Pieter Abbeel holds concurrent appointments as a Professor at UC Berkeley and as an Amazon Scholar. This paper describes work performed at UC Berkeley and is not associated with Amazon.

\bibliographystyle{unsrtnat}
\bibliography{references}
\end{document}